\documentclass[]{aipher_paper}
\usepackage{amsmath,amssymb,amsthm,mathtools}
\usepackage{graphicx}
\usepackage{booktabs}
\usepackage{tabularx,array}
\usepackage{makecell,adjustbox}
\theoremstyle{plain}
\newtheorem{theorem}{Theorem}[section]
\newtheorem{proposition}[theorem]{Proposition}

\newtheorem{corollary}[theorem]{Corollary}
\theoremstyle{definition}
\newtheorem{definition}[theorem]{Definition}

\newcommand{\R}{\mathbb{R}}

\newcommand{\Hyp}{\mathbb{H}}

\newcommand{\Spd}{\mathcal{S}_{++}}
\newcommand{\Tp}{T_p\Hyp^n_\kappa}

\newcommand{\Lin}[2]{\langle #1,\, #2\rangle_L}

\newcommand{\normL}[1]{\lVert #1\rVert_L}

\newcommand{\Log}{\mathrm{Log}}

\newcommand{\tr}{\operatorname{tr}}

\newcolumntype{C}[1]{>{\centering\arraybackslash}p{#1}}

\title{Beyond Shared Metrics: Learning Target-Aware Metrics for Protein-Ligand Affinity Ranking}

\author[1,3,6,*]{Kelin Wu}
\author[1,*]{Xin Hong}
\author[1,5,6]{Bowen Gao}
\author[1,5,6]{Haichuan Tan}
\author[4]{Jingbo Hu}
\author[1,2,\dagger]{Yanyan Lan}

\affiliation[1]{Institute for AI Industry Research (AIR), Tsinghua University, Beijing, China}
\affiliation[2]{Beijing Frontier Research Center for Biological Structure, Tsinghua University, Beijing, China}
\affiliation[3]{Qiuzhen College, Tsinghua University, Beijing, China}
\affiliation[4]{School of Pharmaceutical Sciences, Peking University, Beijing, China}
\affiliation[5]{Department of Computer Science and Technology, Tsinghua University, Beijing, China}
\affiliation[6]{AIPher Technology}

\contribution[*]{Equal contribution}
\contribution[\dagger]{Corresponding author.}
\correspondence{\email{lanyanyan@air.tsinghua.edu.cn}}
\abstract{

Protein--ligand affinity ranking is a fundamental task in drug discovery, where candidate molecules are prioritized according to their relative binding affinity for a given target. Recent protein--ligand retrieval models have substantially improved representation learning, yet they all rely on a shared scoring metric across protein targets. This assumption overlooks the heterogeneous criteria by which different targets distinguish ligand variations. We show theoretically that, as target-specific ranking preferences become increasingly heterogeneous, no single shared metric can simultaneously satisfy all protein targets. Motivated by this insight, we propose \emph{DrugLens}, a target-aware scoring framework that preserves a shared Lorentz representation space while learning lightweight target-aware metrics through target-conditioned adaptation. Extensive experiments demonstrate that DrugLens establishes state-of-the-art performance on affinity-ranking benchmarks, improves activity-cliff prediction, and efficiently adapts to previously unseen protein targets using only five labeled ligands, highlighting the practical value of target-aware metrics for drug discovery.

}

\begin{document}
\maketitle
\section{Introduction}
\label{sec:introduction}

Drug discovery begins with identifying promising compounds, where errors introduced at this early stage can propagate into costly failures later in development. Central to this process is accurately ranking candidate molecules by their binding affinity for a given protein target. Accurate affinity ranking is therefore essential for reducing experimental cost and improving the efficiency of drug discovery.


Despite recent advances in protein–ligand affinity prediction~\cite{passaroBoltz2AccurateEfficient2025,fengHierarchicalaffinitylandscape2025,wangLearningProteinLigand2026}, accurately ranking ligand binding affinity across diverse protein targets remains challenging. The primary difficulty lies in the heterogeneous ways that different targets respond to ligand variations. Each binding pocket defines a distinct interaction landscape, resulting in target-specific protein–ligand interactions~\cite{copelandDrugtargetresidencetime2006,liuBindingAffinityPrediction2025}. More importantly, different targets distinguish ligand variations according to different affinity response patterns rather than a universal scoring rule. Consequently, even subtle ligand modifications may induce dramatically different affinity changes across targets, as exemplified by activity cliffs and target selectivity~\cite{vantilborgExposingLimitationsMolecular2022}. Accurate affinity ranking therefore requires modeling not only target-specific interaction patterns, but also how different targets distinguish ligand variations when determining binding affinity.



\begin{figure}[t]
    \centering
    \includegraphics[width=\linewidth]{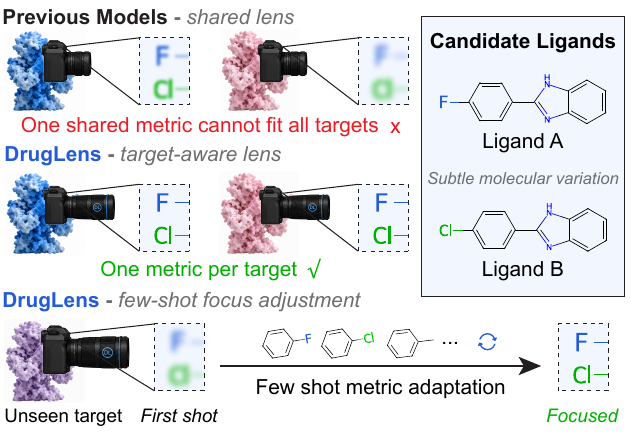}
    \caption{
Overview of \textit{DrugLens}. A single shared scoring metric cannot accommodate the heterogeneous ranking preferences of different protein targets. DrugLens preserves a shared representation space while learning a target-aware metric for each target. For previously unseen targets, the metric can be efficiently adapted using only a handful of labeled ligands.}
    \label{fig:druglens_overview}
\end{figure}


Recent protein--ligand retrieval models have primarily addressed target heterogeneity through increasingly expressive representation learning. Given a protein pocket $p$ and a ligand $m$, these methods learn representations $z_p$ and $z_m$, and compute their affinity score as
\begin{equation}
s(p,m)=f(z_p,z_m),
\end{equation}
where the scoring function $f$ is shared across all protein targets. DrugCLIP employs large-scale contrastive learning~\cite{gaoDrugCLIPContrastiveProteinMolecule2023,jiaDeepcontrastivelearning2026}, LigUnity introduces affinity-ranking supervision~\cite{fengHierarchicalaffinitylandscape2025}, and HypSeek further adopts Lorentz hyperbolic representations~\cite{wangLearningProteinLigand2026}. While these approaches improve the quality of learned representations, they all score ligands using the same shared metric.



This naturally raises a fundamental question: is a single shared scoring metric sufficient for all protein targets? Empirical studies have consistently shown that the effectiveness of a scoring function varies substantially across protein targets, with target-specific scoring functions often outperforming general models trained across diverse protein families~\cite{zhuAssessmentGeneralizationAbilities2022}. Since Lorentz retrieval has recently emerged as a highly effective paradigm for protein--ligand affinity ranking, we use it as a concrete setting to study this question theoretically. Our analysis (Theorem~\ref{thm:shared-margin}) shows that the optimal shared margin is determined by the compatibility of target-specific ranking constraints. As these constraints become increasingly heterogeneous, the optimal margin can collapse to zero, revealing a fundamental limitation of shared scoring metrics.


Motivated by this analysis, we propose {\em DrugLens}, a target-aware scoring framework for protein--ligand affinity ranking. Instead of comparing all protein--ligand pairs using a shared scoring metric, DrugLens learns a target-aware metric for each protein target, yielding the affinity score
\begin{equation}
s(p,m)=f_p(z_p,z_m),
\end{equation}
where the scoring function $f_p$ is conditioned on the protein target. Concretely, DrugLens preserves the shared Lorentz representation space of hyperbolic retrieval while replacing the shared local metric with a lightweight target-aware metric learned through a target-conditioned adaptation module.

Extensive experiments consistently validate the central premise of DrugLens. On three affinity-ranking benchmarks (JACS, MERCK, and Hermite), DrugLens achieves state-of-the-art performance, improving Spearman's correlation by up to 17.1\% on the more challenging MERCK and Hermite benchmarks, with larger gains on the chemically and target-wise more diverse MERCK and Hermite evaluations. DrugLens also improves activity-cliff prediction on MoleculeACE~\cite{vantilborgExposingLimitationsMolecular2022}, increasing target-macro accuracy by up to 23.1\% and demonstrating a stronger ability to distinguish subtle ligand modifications that induce large binding-affinity changes. More importantly, DrugLens naturally supports efficient adaptation to previously unseen protein targets: with only five labeled ligands, tuning a lightweight target-aware metric substantially recovers the performance lost under target shift, while requiring only a few hundred trainable parameters.

In summary, this paper makes the following contributions:

\begin{itemize}
    \item We present a theoretical analysis of target-aware scoring for protein--ligand affinity ranking, revealing a fundamental limitation of shared metrics in Lorentz hyperbolic retrieval.

    \item We propose DrugLens, a target-aware scoring framework that preserves a shared Lorentz representation space while learning lightweight target-aware metrics through target-conditioned adaptation.

    \item Extensive experiments demonstrate that DrugLens establishes new state of the art on multiple affinity-ranking benchmarks, improves activity-cliff prediction, and enables efficient adaptation to previously unseen protein targets with only a handful of labeled ligands.
\end{itemize}

\section{Related Work}


\paragraph{Affinity ranking.}
Accurate ranking of ligand binding affinities is essential for drug discovery but remains computationally challenging. Physics-based methods such as FEP+~\cite{wangAccurateReliablePrediction2015} and MM-GB/SA~\cite{genhedenMMPBSAMM2015} achieve high accuracy through alchemical free-energy calculations and implicit-solvent models, respectively, but require expensive conformational sampling. Recent deep learning approaches instead improve affinity ranking through increasingly expressive protein--ligand representation learning. PBCNet~\cite{yuComputingrelativebinding2023} models pairwise ligand differences with graph neural networks, EHIGN~\cite{yangInteractionBasedInductiveBias2024} represents protein--ligand interactions using heterogeneous graphs, LigUnity~\cite{fengHierarchicalaffinitylandscape2025} combines contrastive retrieval with listwise ranking for joint global screening and local prioritization, and HypSeek~\cite{wangLearningProteinLigand2026} further introduces Lorentz hyperbolic representations with geometric supervision for fine-grained affinity ranking. Despite their architectural differences, these methods all improve representation learning while relying on a shared scoring metric across protein targets.



\paragraph{Pocket heterogeneity and target-specific scoring.}
Protein targets exhibit heterogeneous affinity landscapes, causing similar ligand modifications to induce distinct affinity responses across targets~\citep{gao2013comprehensive,weikl2014conformational}. This heterogeneity is reflected in the inconsistent cross-target performance of generic scoring functions~\citep{guedes2021new,zhuAssessmentGeneralizationAbilities2022}. Accordingly, target-specific scoring functions have been developed to capture target-dependent interaction patterns, with deep learning models consistently outperforming general-purpose scoring rules in virtual screening~\citep{wang2019improving}. Together, these findings suggest that affinity ranking should account for target-dependent scoring criteria rather than relying on a universal scoring function.

\paragraph{Distance-based Lorentz retrieval.}
Lorentz hyperbolic retrieval has recently emerged as an effective paradigm for distance-based retrieval, learning representations in the Lorentz model and ranking candidates by hyperbolic distance. It has been successfully applied to multimodal retrieval, medical image--report retrieval, and dense retrieval~\citep{desai2023hyperbolic,Pal2024CompositionalEL,poppi2025hyperbolic,qiao2025hyden,madhu2026hyprag}. Existing Lorentz retrieval methods primarily improve representation learning while relying on a shared Lorentzian metric for all queries, leaving query-specific metric adaptation unexplored.

\section{Limitations of Shared Metrics}\label{sec:formulation}

\subsection{Preliminaries: Lorentz Hyperbolic Geometry}
\label{sec:prelim}

We briefly review the Lorentz model, since DrugLens preserves the shared hyperbolic representation space while modifying the local distance measurement in its tangent spaces.

Let $\Hyp^n_\kappa$ denote the $n$-dimensional hyperboloid with
constant curvature $-\kappa$:
\begin{equation}
  \Hyp^n_\kappa
  =
  \left\{
    x \in \R^{n+1}
    :
    \Lin{x}{x} = -\frac{1}{\kappa},
    \ x_0 > 0
  \right\}.
\end{equation}
Here $\Lin{\cdot}{\cdot}$ is the Lorentz bilinear form
\begin{equation}
  \Lin{x}{y}
  =
  -x_0 y_0
  +
  \sum_{i=1}^n x_i y_i .
\end{equation}

For any point $p \in \Hyp^n_\kappa$, the tangent space is
\begin{equation}
  \Tp
  =
  \left\{
    v \in \R^{n+1}
    :
    \Lin{p}{v} = 0
  \right\}.
\end{equation}
The Lorentz form restricted to $\Tp$ is positive definite. Therefore,
\begin{equation}
  \normL{v}
  =
  \sqrt{\Lin{v}{v}}
\end{equation}
is a genuine inner-product norm on $\Tp$. We use this norm to identify
$\Tp \cong \R^n$ with the standard inner product, as described in
\S\ref{sec:bundle}.

The geodesic distance between $p,m \in \Hyp^n_\kappa$ is
\begin{equation}
  d_H(p,m)
  =
  \frac{1}{\sqrt{\kappa}}\,
  \operatorname{arcosh}
  \bigl(
    -\kappa \Lin{p}{m}
  \bigr).
\end{equation}
For $m \in \Hyp^n_\kappa$, the logarithmic map gives
\begin{equation}
  v_{p,m}
  =
  \Log_p(m)
  \in
  \Tp,
  \qquad
  d_H(p,m)
  =
  \normL{v_{p,m}} .
\end{equation}

\subsection{Generalizing Lorentz Geodesic Distance}
\label{sec:bundle}
Standard Lorentz retrieval ranks candidate ligands solely by their geodesic distance to the target representation. DrugLens preserves the shared Lorentz representation space but revisits the local distance measurement used for affinity scoring.

For a target representation $p_t\in\Hyp^n_\kappa$ and a ligand $m$,
write the target-centered displacement
\begin{equation}
  v_{t,m}
  =
  \Log_{p_t}(m)
  \in
  T_{p_t}\Hyp^n_\kappa .
\end{equation}
By \S\ref{sec:prelim},
\begin{equation}
  d_H(p_t,m)^2
  =
  \normL{v_{t,m}}^2
  =
  \Lin{v_{t,m}}{I v_{t,m}} .
\end{equation}
Thus the standard geodesic distance is the identity quadratic form
on the target-centered tangent displacement:
\begin{equation}
  s_I(p_t,m)
  =
  - d_H(p_t,m)^2
  =
  - \Lin{v_{t,m}}{I v_{t,m}} .
\end{equation}
DrugLens keeps the Lorentz manifold fixed and changes this
local measurement rule.

Throughout, we identify each tangent space $\Tp$ with $\R^n$ via an
orthonormal basis for the restricted Lorentz inner product
$\Lin{\cdot}{\cdot}$, which is positive definite on $\Tp$. Under this
identification, $\Lin{u}{v}$ becomes the standard inner product $u^\top v$.

\begin{definition}[Scoring form and distance-based score]
\label{def:scoring}
A \emph{scoring form} at $p$ is a symmetric positive-definite (SPD)
\textit{metric operator} $A\in\Spd(\Tp)$. It induces the squared length
\begin{equation}
  D^2_{A}(v)
  =
  \Lin{v}{A v},
\end{equation}
and the ranking score
\begin{equation}
  s_{A}(p,m)
  =
  -D^2_{A}(v_{p,m}) .
\end{equation}
The SPD condition ensures that
\begin{equation}
  D^2_{A}(v) > 0
  \qquad
  \text{for every } v\neq 0 ,
\end{equation}
so the readout remains a valid tangent-displacement measure.
\end{definition}

This formulation naturally defines three levels of metric flexibility. At one extreme, standard Lorentz retrieval uses the identity metric ($A=I$) for every protein target. At the other extreme, each target may learn an arbitrary SPD metric. We first analyze why sharing a single metric across all protein targets is fundamentally restrictive.

\subsection{Theoretical Limitation Analysis}
\label{sec:shared-fail}


The key question is whether a single metric can simultaneously satisfy the ranking preferences of all protein targets. We show that every experimentally observed ranking contributes one linear constraint on the metric. A shared metric must satisfy all such constraints, leading to a global feasibility problem.

Consider a target $t$ and an ordered ligand pair $(a,b)$ with
$y_a>y_b$, where $a$ is the stronger binder and $b$ is the weaker
binder. Since the score is negative distance, a correct ranking requires
the weaker ligand to be measured farther from the target:
\begin{equation}
D_A^2(v_{t,b}) - D_A^2(v_{t,a}) > 0 .
\end{equation}
Using $D_A^2(v)=\langle v,Av\rangle_L$, and identifying the tangent
space with $\mathbb R^d$, this inequality becomes
\begin{equation}
v_{t,b}^{\top} A v_{t,b}
-
v_{t,a}^{\top} A v_{t,a}
>0 .
\end{equation}
Equivalently,
$
\tr\!\left(A
\left(
v_{t,b}v_{t,b}^{\top}
-
v_{t,a}v_{t,a}^{\top}
\right)\right)>0 .
$
Thus each ordered pair contributes a symmetric constraint matrix
\begin{equation}
N_{t,a,b}
=
v_{t,b}v_{t,b}^{\top}
-
v_{t,a}v_{t,a}^{\top},
\end{equation}
and the metric must have positive inner product with this matrix.

If each target has its own metric $A_t$, these constraints are solved
separately for each target. A shared metric $G$, however, must satisfy
\begin{equation}
\tr(GN_k)>0,\qquad k=1,\dots,K,
\end{equation}
for all ordered pairs pooled across all targets. This is a strong
requirement: a direction that increases the margin for one target may
decrease the margin for another if their ordered-pair constraints point
in different directions in the space of symmetric matrices.

How well can a single shared metric satisfy all pooled constraints? We answer this by defining the optimal worst-case shared margin
\begin{equation}
\gamma^\star
=
\max_{\substack{G\in S(\mathbb R^d)\\ \|G\|_F\le 1}}
\min_{1\le k\le K}
\tr(GN_k).
\end{equation}

\begin{theorem}[Shared margin equals distance to the constraint hull]
\label{thm:shared-margin}
Let $\{N_k\}_{k=1}^K\subset S(\mathbb R^d)$ be the pooled ordered-pair
constraint matrices. Then
\begin{equation}
\gamma^\star
=
\operatorname{dist}\!\left(0,\operatorname{conv}\{N_1,\dots,N_K\}\right)
=
\min_{\lambda\in\Delta_K}
\left\|
\sum_{k=1}^K \lambda_k N_k
\right\|_F .
\end{equation}
Consequently, the pooled constraints admit a strictly positive shared
symmetric margin if and only if
$0\notin\operatorname{conv}\{N_k\}$. If two constraints satisfy
$N_{k'}=-N_k$, then $0\in\operatorname{conv}\{N_k\}$ and
$\gamma^\star=0$. Since $S_{++}\subset S$, the same value upper bounds
the best margin achievable by any shared SPD metric.
\end{theorem}

The theorem provides a geometric explanation for why shared metrics fail.
If all targets impose compatible metric constraints, the convex hull of
their constraint matrices stays away from the origin, and one shared
metric can achieve a positive uniform margin. If target constraints
disagree, the hull can approach or contain the origin, and the best
shared worst-case margin collapses. 
This characterization is conditional on the realized target-centered
displacements. Under end-to-end training, representations and metrics
co-adapt, and we provide the corresponding analysis in
Appendix C.


This observation motivates target-aware metrics. The remaining question is how much target-specific flexibility is needed. We adopt the lowest-capacity nontrivial correction
and characterize its optimal one-mode approximation below.

\section{DrugLens}\label{sec:rankone}

\subsection{Target-Conditioned Metric Operator}
\label{sec:target_conditioned_metric}

The shared-margin analysis motivates assigning each target a private
metric. However, a full metric
$A_p^\star\in S_{++}(\mathbb R^d)$ has $O(d^2)$ degrees of freedom
and is difficult to estimate from the limited and noisy affinity
measurements available for each target. We therefore seek a
low-capacity approximation that retains only the most important
target-specific directions.

We separate the shared identity geometry from the target-specific
correction:
\begin{equation}
  A_p^\star
  =
  I+B_p,
  \qquad
  B_p
  =
  A_p^\star-I
  \in S(\mathbb R^d).
  \label{eq:full_metric_correction}
\end{equation}

\paragraph{Spectral decomposition.}
Since $B_p$ is real and symmetric, the spectral theorem gives
\begin{equation}
  B_p
  =
  \sum_{k=1}^{d}
  \lambda_{p,k}
  u_{p,k}u_{p,k}^{\top},
  \qquad
  |\lambda_{p,1}|
  \ge
  \cdots
  \ge
  |\lambda_{p,d}|,
  \label{eq:metric_correction_spectrum}
\end{equation}
where $\{u_{p,k}\}_{k=1}^{d}$ is an orthonormal basis. Thus, a
full target metric can be interpreted as applying independent
corrections along orthogonal directions. Since $A_p^\star$ is SPD,
its eigenvalues satisfy
$1+\lambda_{p,k}>0$.

\paragraph{Best rank-$r$ approximation.}
The Eckart--Young--Mirsky theorem identifies the optimal truncation
of this spectral correction.

\begin{theorem}[Eckart--Young--Mirsky approximation]
\label{thm:eym-symmetric}
Let
\[
  B
  =
  \sum_{k=1}^{d}
  \lambda_k u_ku_k^\top
  \in S(\mathbb R^d),
  \qquad
  |\lambda_1|
  \ge
  \cdots
  \ge
  |\lambda_d|.
\]
A best rank-$r$ approximation of $B$ under the Frobenius norm is
\begin{equation}
  B^{(r)}
  =
  \sum_{k=1}^{r}
  \lambda_k u_ku_k^\top,
  \qquad
  \min_{\operatorname{rank}(C)\le r}
  \|B-C\|_F^2
  =
  \sum_{k=r+1}^{d}\lambda_k^2.
  \label{eq:best_rank_r_approximation}
\end{equation}
\end{theorem}


\paragraph{Rank-one specialization.}
DrugLens adopts the lowest-capacity nontrivial case, $r=1$,
trading expressive power for statistical efficiency under the
limited target-specific supervision available during pretraining.

\begin{proposition}[Best one-mode target correction]
\label{prop:eckart-young}
Let
\[
  B
  =
  \sum_{k=1}^{d}
  \lambda_k u_ku_k^\top,
  \qquad
  |\lambda_1|
  \ge
  \cdots
  \ge
  |\lambda_d|.
\]
Then
\begin{equation}
  \min_{\beta\in\mathbb R,\ \|q\|_2=1}
  \left\|
    B-\beta qq^\top
  \right\|_F^2
  \label{eq:best_rank_one_problem}
\end{equation}
is attained by
$
  q^\star=u_1,
  \beta^\star=\lambda_1.
  \label{eq:best_rank_one_solution}
$
If the largest-magnitude eigenvalue is not unique, any corresponding
unit eigenvector is optimal.
\end{proposition}

This motivates approximating the unknown target correction by
$
  B_p
  \approx
  \beta_p q_pq_p^\top.
$
We parameterize
$\beta_p=\rho_p-1$ with $\rho_p>0$, yielding the DrugLens metric
\begin{equation}
  A_p
  =
  I+
  (\rho_p-1)q_pq_p^\top.
  \label{eq:druglens_rank_one_metric}
\end{equation}


For fixed embeddings, an optimal metric axis $q_p$ admits a
closed-form characterization; see
Appendix B.
In DrugLens, the metric head predicts $(q_p,\rho_p)$ from the pocket
representation and learns end-to-end through the ranking objectives.

\subsection{Implementation}
\label{sec:Implementation}

\paragraph{Shared representation backbone.}
For assay $\mathcal A_i$, let
$x_i^{\mathrm{poc}}$ denote the pocket structure,
$x_{ij}^{\mathrm{mol}}$ the $j$-th ligand,
and $S_i$ the corresponding protein sequence.
Following HypSeek, DrugLens adopts the same backbone
to encode the three modalities into Euclidean representations
$e_i^{\mathrm{poc}}$,
$e_{ij}^{\mathrm{mol}}$,
and
$e_i^{\mathrm{seq}}$.
These representations are then mapped to the shared Lorentz
space, yielding
$h_i^{\mathrm{poc}}$,
$h_{ij}^{\mathrm{mol}}$,
and
$h_i^{\mathrm{seq}}
\in \mathbb H_\kappa^n$.
The pocket representation
$e_i^{\mathrm{poc}}$
is subsequently used to predict the target-aware metric,
while the Lorentz embeddings are used for affinity scoring.

\paragraph{Target conditioning.}
DrugLens uses a lightweight metric head that takes
$e_i^{\mathrm{poc}}$ as input and predicts a unit tangent direction
$
  q_i
  \in
  T_{h_i^{\mathrm{poc}}}\mathbb H_\kappa^n
$
and a positive metric strength
\begin{equation}
  a_i
  =
  a_{\max}\tanh(\widetilde a_i),
  \qquad
  \rho_i
  =
  \exp(a_i)>0.
  \label{eq:target_metric_strength}
\end{equation}
The associated rank-one operator is
\begin{equation}
  A_i
  =
  I+
  (\rho_i-1)
  q_i\otimes_L q_i,
  \label{eq:target_metric_operator}
\end{equation}
where
$
  (q_i\otimes_L q_i)v
  =
  q_i\langle q_i,v\rangle_L.
$
For ligand $j$ in assay $\mathcal A_i$, we first compute its
pocket-centered tangent displacement
\begin{equation}
  v_{ij}
  =
  \operatorname{Log}_{h_i^{\mathrm{poc}}}
  \left(h_{ij}^{\mathrm{mol}}\right)
  \in
  T_{h_i^{\mathrm{poc}}}\mathbb H_\kappa^n.
  \label{eq:pocket_centered_displacement}
\end{equation}
The target-conditioned squared distance and affinity score are
\begin{equation}
\begin{aligned}
  D_{A_i}^2(i,j)
  &=
  \langle v_{ij},v_{ij}\rangle_L
  +
  (\rho_i-1)
  \langle v_{ij},q_i\rangle_L^2,\\
  s_{ij}^{\mathrm{poc}}
  &=
  -D_{A_i}^2(i,j).
\end{aligned}
\label{eq:druglens_metric_score}
\end{equation}
All ligands belonging to the same assay share the same
$(q_i,\rho_i)$ and hence the same $A_i$. The exact construction of
$q_i$ and the architecture of the metric head are deferred to
Appendix A.2.

\subsection{Training Objectives}
\label{sec:training_objectives}

DrugLens retains the assay-organized training objectives of
HypSeek. The proposed target-conditioned score in
Eq.~\eqref{eq:druglens_metric_score} replaces the original
pocket--ligand readout, while the sequence branch remains
unchanged and continues to provide auxiliary supervision during
training. For the pocket branch, the target-aware score is
converted to logits by
$\ell_{ij}^{\mathrm{poc}}=s_{ij}^{\mathrm{poc}}/\tau$.

\paragraph{Inherited objectives.}
For each query branch
$u\in\{\mathrm{poc},\mathrm{seq}\}$,
we retain the bidirectional assay-level contrastive loss
$\mathcal L_{\mathrm{cont}}^{u}$ and the Plackett--Luce
listwise ranking loss
$\mathcal L_{\mathrm{rank}}^{u}$ from HypSeek.
Their exact formulations are provided in
Appendix A.3.

\paragraph{Elliptical cone supervision.}
To make the geometric regularization consistent with the learned
target-aware metric, DrugLens adapts the original pocket-centered cone supervision accordingly.
For tangent vectors
$a,b\in T_{h_i^{\mathrm{poc}}}\mathbb H_\kappa^n$, define
\begin{equation}
  \langle a,b\rangle_{A_i}
  =
  \langle a,A_i b\rangle_L.
  \label{eq:main_metric_inner_product}
\end{equation}
The angle induced by the learned metric is
\begin{equation}
  \cos\phi_{A_i}(v_{ij},c_i)
  =
  \frac{
    \langle v_{ij},c_i\rangle_{A_i}
  }{
    \sqrt{
      \langle v_{ij},v_{ij}\rangle_{A_i}
    }
    \sqrt{
      \langle c_i,c_i\rangle_{A_i}
    }
  },
  \label{eq:main_metricized_angle}
\end{equation}
where $c_i$ denotes the cone axis at
$h_i^{\mathrm{poc}}$.

Let $\mathcal S_i^{\mathrm{cone}}$ denote the ligands receiving cone
supervision, and let $\nu_{ij}\ge 0$ denote their assay- and
batch-level normalization weights. Using
$[z]_+=\max(z,0)$, the radial and angular penalties take the form
\begin{align}
  \mathcal L_{\mathrm{rad}}
  &=
  \sum_i
  \sum_{j\in\mathcal S_i^{\mathrm{cone}}}
  \nu_{ij}
  \left[
    D_{A_i}(i,j)-r_{ij}
  \right]_+,
  \label{eq:main_radial_loss}\\
  \mathcal L_{\mathrm{ang}}
  &=
  \sum_i
  \sum_{j\in\mathcal S_i^{\mathrm{cone}}}
  \nu_{ij}
  \left[
    \phi_{A_i}(v_{ij},c_i)
    -
    \eta_{ij}\omega_i
  \right]_+,
  \label{eq:main_angular_loss}
\end{align}
where $r_{ij}$ is the ligand-specific radial limit and
$\eta_{ij}\omega_i$ is its admissible angular aperture. The complete cone objective is
\begin{equation}
  \mathcal L_{\mathrm{cone}}
  =
  \lambda_{\mathrm{rad}}
  \mathcal L_{\mathrm{rad}}
  +
  \lambda_{\mathrm{ang}}
  \mathcal L_{\mathrm{ang}}.
  \label{eq:main_elliptical_cone}
\end{equation}
The resulting cone regularization is therefore elliptical, with its anisotropy determined by $(q_i,\rho_i)$.
The definitions of the active-ligand set
$\mathcal S_i^{\mathrm{cone}}$
and normalization weights
$\nu_{ij}$
are deferred to
Appendix A.4.

\paragraph{Regularization.}
Following HypSeek, we retain the intra-assay heterogeneity
regularizer $R_{\mathrm{het}}$, which emphasizes highly ranked active
ligands within each assay. To stabilize the learned
target-conditioned metric and avoid degenerate solutions, DrugLens
further introduces the metric regularizer
$\mathcal L_{\mathrm{metric}}$ that regularizes the metric geometry through identity,
orthogonality, and tangent-space constraints. Their exact formulations and
coefficients are provided in
Appendices A.3 and
A.5, respectively.

\paragraph{Overall objective.}
The overall training objective is
\begin{equation}
\begin{aligned}
  \mathcal L_{\mathrm{total}}
  ={}&
  \lambda_{\mathrm{HCC}}
  \Big[
    \alpha_{\mathrm{poc}}
    \left(
      \mathcal L_{\mathrm{cont}}^{\mathrm{poc}}
      +
      \mathcal L_{\mathrm{rank}}^{\mathrm{poc}}
    \right)\\
  &\qquad+
    \alpha_{\mathrm{seq}}
    \left(
      \mathcal L_{\mathrm{cont}}^{\mathrm{seq}}
      +
      \mathcal L_{\mathrm{rank}}^{\mathrm{seq}}
    \right)
  \Big]\\
  &+
  \gamma_{\mathrm{cone}}
  \mathcal L_{\mathrm{cone}}
  +
  \lambda_{\mathrm{het}}
  R_{\mathrm{het}}
  +
  \lambda_{\mathrm{metric}}
  \mathcal L_{\mathrm{metric}}.
\end{aligned}
\label{eq:main_complete_objective}
\end{equation}
During training, both the pocket and sequence branches contribute
to learning the shared representations, while the elliptical cone
and metric regularizers are applied only to the pocket branch.
During inference, the sequence branch is discarded and candidate
ligands are ranked solely by $s_{ij}^{\mathrm{poc}}$ in
Eq.~\eqref{eq:druglens_metric_score}.
Additional implementation and optimization details are provided in Appendix A.

\subsection{Metric Expansion for Few-Shot Adaptation}
\label{sec:fewshot_metric_expansion}




The rank-one metric is adopted during pretraining to balance
target-specific flexibility and statistical efficiency under
limited supervision. During few-shot adaptation, we freeze the
shared representation and optimize only the target-specific metric.
Rather than directly fine-tuning the pretrained rank-one metric, we
expand it to rank four to increase target-specific adaptation
capacity. The pretrained rank-one metric initializes the first component,
while the remaining three directions are initialized with unit
metric strength ($\rho_{t,r}=1$).
\begin{equation}
  A_t^{(4)}
  =
  I+
  \sum_{r=1}^{4}
  (\rho_{t,r}-1)
  q_{t,r}\otimes_L q_{t,r}.
  \label{eq:fewshot_rank_four_metric}
\end{equation}
This initialization preserves the pretrained rank-one metric at the start of adaptation.


Despite the increased metric capacity, adaptation remains lightweight:
only the pocket-specific direction matrix
$\widetilde B_t^{(4)}\in\mathbb R^{n\times4}$ and strength vector
$\widetilde a_t^{(4)}\in\mathbb R^4$ are optimized, totaling
$4n+4=516$ trainable parameters for $n=128$. The adapter is trained
with pairwise ranking supervision and regularization toward its
initialization. Further implementation details are provided in
Appendix A.8.

\begin{table}[t]
\centering
\resizebox{\textwidth}{!}{%
\begin{tabular}{@{}llcccccc@{}}
\toprule
\multirow{2}{*}{\textbf{Type}}
& \multirow{2}{*}{\textbf{Method}}
& \multicolumn{2}{c}{\textbf{JACS}}
& \multicolumn{2}{c}{\textbf{Merck}}
& \multicolumn{2}{c}{\textbf{Hermite}} \\
\cmidrule(lr){3-4}
\cmidrule(lr){5-6}
\cmidrule(lr){7-8}
&
& Pearson $r$
& Spearman $\rho$
& Pearson $r$
& Spearman $\rho$
& Pearson $r$
& Spearman $\rho$ \\
\midrule

\multirow{2}{*}{Physics}
& FEP+
& 0.7811 & 0.7595 & 0.6960 & 0.6798 & 0.8804 & 0.8720 \\
& MM-GB/SA
& 0.1489 & 0.2011 & 0.1299 & 0.1299 & 0.2577 & 0.2673 \\

\midrule

\multirow{9}{*}{DL}
& PBCNet
& 0.3939 & 0.3799 & 0.4058 & 0.4075 & 0.4486 & 0.4899 \\
& EHIGN
& 0.5787 & 0.5814 & 0.4246 & 0.3830 & -0.0359 & 0.0535 \\
& GET
& 0.4034 & 0.3753 & 0.4203 & 0.4214 & 0.2241 & 0.3044 \\
& BindNet
& 0.5481 & 0.5368 & 0.4037 & 0.3477 & -0.2069 & -0.1896 \\
& Boltz-2
& 0.5231 & 0.5285 & 0.4298 & 0.4013 & 0.4903 & 0.4000 \\

& LigUnity$_{\mathrm{poc}}$ (ensemble)
& 0.6454 & 0.6460 & 0.5997 & 0.5554 & 0.6797 & 0.6543 \\

& LigUnity$_{\mathrm{poc}}$ (mean$_{\mathrm{std}}$)
& $0.5705_{0.1955}$
& $0.5774_{0.2097}$
& $0.5323_{0.1865}$
& $0.4994_{0.1773}$
& $0.6047_{0.0554}$
& $0.6008_{0.0321}$ \\

& HypSeek (ensemble)
& 0.7742 & 0.7819 & 0.6120 & 0.5447 & 0.6612 & 0.5929 \\

& HypSeek (mean$_{\mathrm{std}}$)
& $0.7186_{0.1157}$
& $0.7239_{0.1321}$
& $0.5606_{0.1738}$
& $0.5034_{0.1739}$
& $0.5978_{0.0559}$
& $0.5338_{0.0441}$ \\

\midrule

\multirow{2}{*}{Ours}
& \textbf{DrugLens (ensemble)}
& \textbf{0.7793}
& \textbf{0.7826}
& \textbf{0.6851}
& \textbf{0.6248}
& \textbf{0.7162}
& \textbf{0.7031} \\

& \textbf{DrugLens (mean$_{\mathbf{std}}$)}
& $\mathbf{0.7200}_{\mathbf{0.0136}}$
& $\mathbf{0.7237}_{\mathbf{0.0364}}$
& $\mathbf{0.6317}_{\mathbf{0.0300}}$
& $\mathbf{0.5894}_{\mathbf{0.0352}}$
& $\mathbf{0.6583}_{\mathbf{0.0345}}$
& $\mathbf{0.6244}_{\mathbf{0.0368}}$ \\

\bottomrule
\end{tabular}%
}
\caption{Affinity ranking results on the JACS, MERCK, and Hermite benchmark datasets.}
\label{tab:affinity-ranking-results}
\end{table}

\section{Experiments}

\subsection{Experimental Setup}


\paragraph{Implementation Details.}
We adopt the same curated assay-level training dataset as HypSeek~\cite{wangLearningProteinLigand2026} and LigUnity~\cite{fengHierarchicalaffinitylandscape2025}, which is constructed from ChEMBL~\cite{mendez2019chembl}, BindingDB~\cite{gilson2016bindingdb}, and PDBBind~\cite{liu2017forging}. DrugLens shares the same three-tower backbone as HypSeek, consisting of Uni-Mol pocket and ligand encoders together with an ESM-2 protein sequence encoder. The proposed target-aware metric head is implemented as a lightweight two-layer MLP operating on the pocket representations.

\begin{figure}[t]
    \centering
    \includegraphics[width=\linewidth]{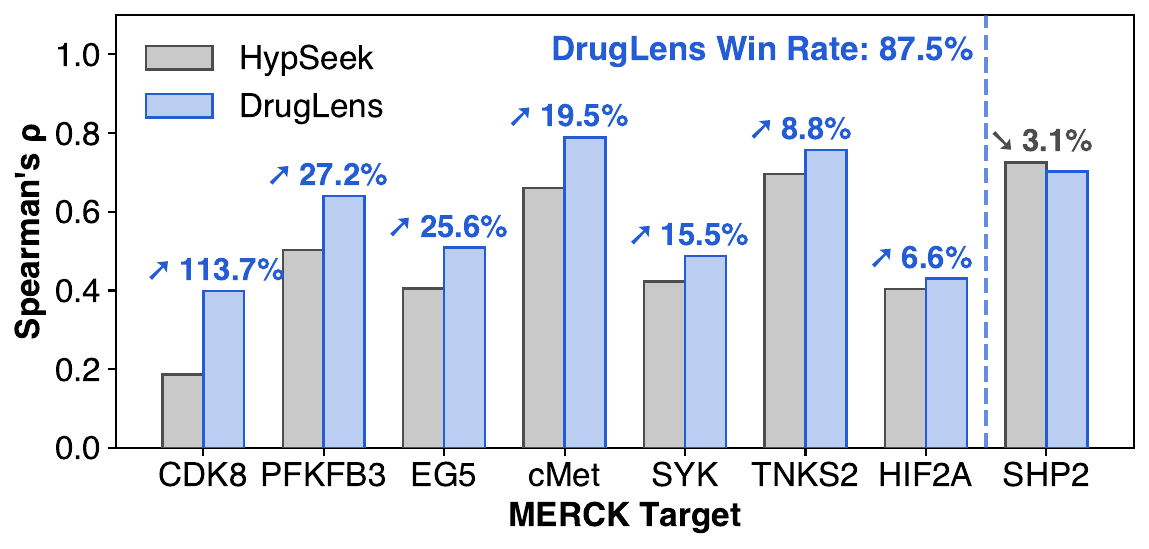}
    \caption{Target-wise Spearman correlation on the MERCK benchmark. DrugLens outperforms HypSeek on seven of eight targets (87.5\% win rate), demonstrating consistent improvements across heterogeneous protein targets.
    }
    \label{fig:merck_target}
\end{figure}

\paragraph{Baselines.}
We compare DrugLens with representative physics-based and learning-based baselines, including FEP+~\cite{wangAccurateReliablePrediction2015}, MM-GB/SA~\cite{genhedenMMPBSAMM2015}, PBCNet~\cite{yuComputingrelativebinding2023}, EHIGN~\cite{yangInteractionBasedInductiveBias2024}, GET~\cite{kong2023generalist}, BindNet~\cite{Feng2023ProteinligandBR}, Boltz-2~\cite{passaroBoltz2AccurateEfficient2025}, LigUnity~\cite{Feng2025HierarchicalAL}, and HypSeek~\cite{wangLearningProteinLigand2026}. HypSeek is the strongest retrieval-based baseline and therefore serves as the primary reference for evaluating the benefit of the proposed target-aware metric.

\paragraph{Evaluation Protocol.}
Affinity-ranking performance is evaluated using Pearson's $r$ and Spearman's $\rho$. All learning-based models are trained using five independent random seeds. For ranking experiments, we report both the ensemble prediction obtained by averaging the five models and the mean$\pm$std over individual runs to assess predictive performance and robustness across random initializations. Additional analyses of metric-specific hyperparameter sensitivity,
parameter overhead, and numerical stability are provided in
Appendix~D.

\begin{figure}[t]
    \centering
    \includegraphics[width=0.75\linewidth]
    {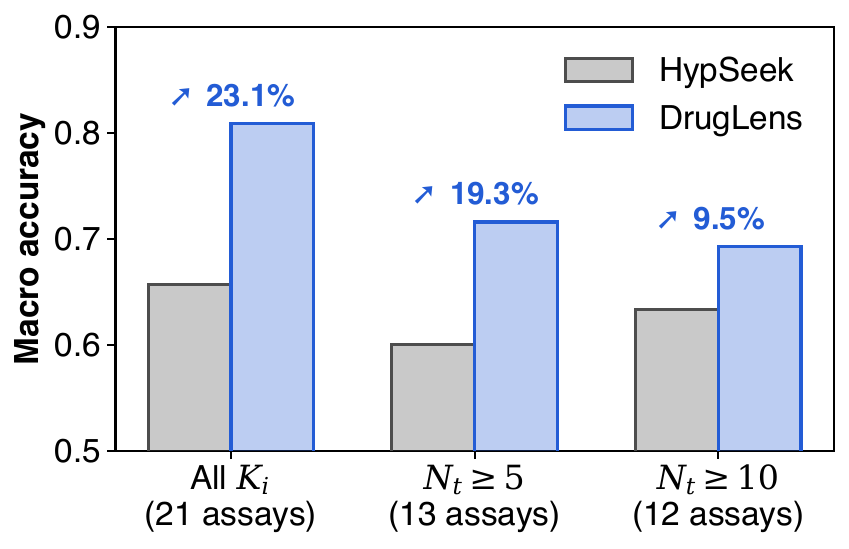}
    \caption{Activity-cliff prediction on the MoleculeACE-Ki CliffPair benchmark. DrugLens consistently improves target-macro direction accuracy over HypSeek across all 21 assays and the subsets containing at least five ($N_t\ge5$) or ten ($N_t\ge10$) cliff pairs.
    }
    \label{fig:moleculeace_cliff_macro}
\end{figure}

\subsection{Affinity Ranking}

\paragraph{Benchmarks.}
We evaluate DrugLens on three complementary affinity-ranking benchmarks. JACS~\citep{wangAccurateReliablePrediction2015} focuses on fine-grained ranking within congeneric lead-optimization series, Merck~\cite{schindler2020large} evaluates larger and more chemically diverse industrial lead-optimization tasks, and Hermite~\citep{zou2025breaking} extends the evaluation to a broader range of heterogeneous proteins.

\paragraph{Overall performance.} Table~\ref{tab:affinity-ranking-results} shows that DrugLens consistently outperforms existing learning-based methods across all three benchmarks, with particularly large gains on the more heterogeneous Merck and Hermite benchmarks. On JACS, DrugLens achieves performance comparable to HypSeek while the ensemble nearly matches FEP+ while requiring only 75.50 ms per score, with an end-to-end computational cost more than five orders of magnitude lower than FEP+ (see Appendix J). On Merck, DrugLens improves the mean Spearman correlation by 17.1\%, achieving the strongest performance among all learning-based methods. Similar gains are observed on Hermite (+17.0\%), demonstrating robust generalization across diverse target families. The relatively modest gains on JACS but substantially larger improvements on Merck and Hermite are consistent with our theoretical analysis that a shared scoring metric becomes increasingly inadequate as target heterogeneity grows.

\paragraph{Target-wise analysis.} To examine whether the improvements are consistent across protein targets rather than driven by a few difficult cases, Figure~\ref{fig:merck_target} compares DrugLens and HypSeek on each MERCK target. DrugLens outperforms HypSeek on seven of the eight targets (87.5\% win rate), with the largest gains on CDK8 (+113.7\%), PFKFB3 (+27.2\%), EG5 (+25.6\%), and cMet (+19.5\%). Only SHP2 shows a slight decrease (3.1\%). These results indicate that the performance gains are broadly consistent across diverse targets instead of being concentrated on a small subset.

\begin{figure}[t]
    \centering
    \includegraphics[width=0.8\linewidth]{
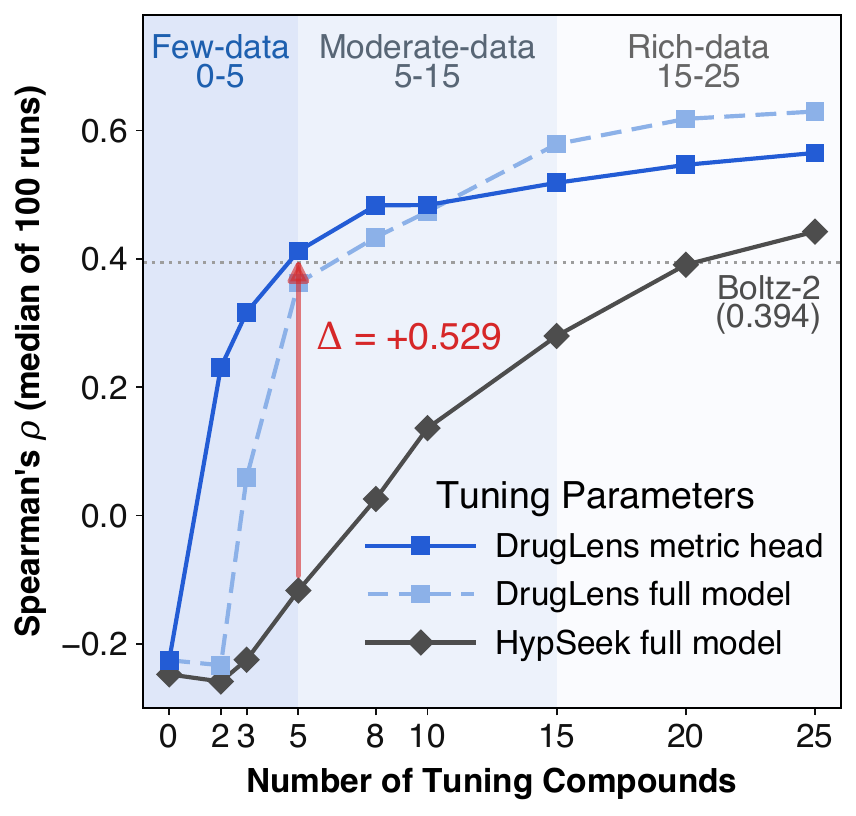}
    \caption{Few-shot adaptation on the single-target OpenBind EV-A71 2A protease benchmark. Curves report the median test-set Spearman correlation over 100 independently sampled adaptation subsets. DrugLens metric-head adaptation freezes the shared representation model and optimizes only the pocket-specific metric, substantially outperforming HypSeek full-model tuning in the five-shot setting.}
    \label{fig:openbind-fewshot-adaptation}
\end{figure}

\subsection{Activity-Cliff Prediction}
\label{sec:moleculeace_cliff}

\paragraph{Benchmark.}
Activity cliffs represent one of the most challenging cases for affinity ranking, where highly similar ligands exhibit substantially different binding affinities. We evaluate DrugLens on the MoleculeACE-Ki CliffPair benchmark~\cite{vantilborgExposingLimitationsMolecular2022}, which contains 661 activity-cliff pairs across 21 protein targets after removing overlap with the training set. Following prior work, we report the target-macro direction accuracy over all assays and the subsets containing at least five ($N_t\ge5$) or ten ($N_t\ge10$) cliff pairs. As the benchmark does not provide pocket structures, AlphaFold 3~\citep{abramson2024accurate} predictions are used for both DrugLens and HypSeek, ensuring a fair comparison.

\paragraph{Results.}
Figure~3 shows that DrugLens consistently improves activity-cliff prediction under all evaluation settings. DrugLens improves the target-macro accuracy from 0.657 to 0.809 (+23.1\%) over all 21 assays, from 0.600 to 0.716 (+19.3\%) on assays containing at least five cliff pairs, and from 0.633 to 0.693 (+9.5\%) on assays containing at least ten cliff pairs. These results demonstrate that target-aware metrics better distinguish subtle ligand variations that induce large target-dependent affinity changes.

\subsection{Few-Shot Target Adaptation}
\label{sec:fewshot_target_adaptation}

\paragraph{Adaptation protocol.}
We evaluate few-shot adaptation on the OpenBind affinity~\citep{openbind2026ev71}, a single-target structure--affinity dataset for EV-A71 2A protease. After quality control, the benchmark contains 494 compounds with experimental affinity labels. We reserve a fixed pool of 25 compounds for adaptation and use the remaining 469 compounds for evaluation. For each tuning size
$n\in\{2,3,5,8,10,15,20,25\}$, we independently sample 100 subsets from the adaptation pool, tune the model, and report the median test-set Spearman correlation. 

We compare full-model tuning of HypSeek and DrugLens with the proposed DrugLens metric-head adaptation. The latter freezes the shared representation model and optimizes only the pocket-specific rank-four metric introduced in Section~4.4. Full-model tuning uses the same sampled compounds and optimization schedule.


\paragraph{Results.}
Figure~\ref{fig:openbind-fewshot-adaptation} shows that DrugLens rapidly adapts to an unseen target with only a handful of labeled compounds. With only five tuning compounds, metric-head adaptation improves the test-set Spearman correlation by 0.529 over full-model tuning of HypSeek. It also surpasses the zero-shot performance of the protein--ligand foundation model Boltz-2, highlighting the benefit of lightweight target-specific adaptation. As more adaptation data become available, full-model tuning achieves a higher performance ceiling, whereas metric-head adaptation remains competitive while optimizing only the target-specific metric. Thus, on EV-A71, metric-only tuning provides an effective low-data adaptation strategy without updating the shared representation. Additional details on few-shot adaptation are provided in Appendix E.

\begin{table}[!htbp]
\centering

\footnotesize
\setlength{\tabcolsep}{1.5pt}
\renewcommand{\arraystretch}{1.03}

\textbf{(a) Metric capacity}

\vspace{2pt}

\begin{tabularx}{\linewidth}
{@{}X X
   C{0.10\linewidth} C{0.10\linewidth}@{}}
\toprule
Variant & Metric & $r$ & $\rho$ \\
\midrule
Shared scoring
  & Identity
  & 0.6950 & 0.6990 \\

\textbf{DrugLens}
  & \textbf{Rank-one target-aware}
  & \textbf{0.7813} & \textbf{0.7823} \\

Higher-capacity metric
  & Rank-two target-aware
  & 0.5972 & 0.5669 \\
\bottomrule
\end{tabularx}

\vspace{5pt}

\textbf{(b) Target-aware metric direction}

\vspace{2pt}

\begin{tabularx}{\linewidth}
{@{}X
   C{0.20\linewidth}
   C{0.18\linewidth}
   C{0.10\linewidth}
   C{0.10\linewidth}@{}}
\toprule
Variant & Target-aware & Learned & $r$ & $\rho$ \\
\midrule
\textbf{DrugLens}
  & Yes & Yes
  & \textbf{0.7813} & \textbf{0.7823} \\

Random direction
  & Yes & No
  & 0.7171 & 0.7162 \\

Shared direction
  & No & Yes
  & 0.6977 & 0.6949 \\

Shared random
  & No & No
  & 0.6868 & 0.6852 \\
\bottomrule
\end{tabularx}

\caption{Ablation of DrugLens on JACS. 
(a) Metric capacity. 
(b) Target awareness and learning of the metric direction.}
\label{tab:ablation}

\end{table}

\subsection{Ablation Studies}
\label{sec:ablation}

Table~\ref{tab:ablation} shows that the rank-one target-aware variant outperforms the
shared identity metric and, under the present supervision and
optimization protocol, the tested rank-two variant. We interpret the
latter as an empirical capacity choice rather than evidence that
higher-rank metrics are intrinsically unsuitable. Ablations reveal that both target awareness and
learning the metric direction are essential. Replacing the learned
direction with a fixed random one reduces performance, while sharing
a common metric direction across all targets causes an even larger
degradation. These results support the central premise of DrugLens
that target heterogeneity is most effectively modeled by adapting a
lightweight learned target-aware metric while preserving a shared
representation.

\subsection{Real-World Applications of DrugLens in Drug Discovery}
\label{sec:prospective_hit_discovery}

DrugLens has been deployed as a core component of AIPher's drug discovery pipeline, supporting affinity prediction and compound prioritization across diverse therapeutic targets. In multiple prospective virtual screening campaigns, DrugLens-assisted screening achieved primary hit rates exceeding 20\%. DrugLens has also been integrated into PharmAgents2~\cite{tan2026pharmagents2}, AIPher's autonomous drug discovery system, facilitating the identification of experimentally validated active compounds through the exploration of previously uncharacterized binding sites, as exemplified by LpxH and JAK1. Furthermore, DrugLens has contributed to hit discovery across multiple proprietary drug discovery programs at AIPher. Notably, in one of these programs, a single round of DrugLens-assisted virtual screening yielded an experimentally validated hit with subnanomolar binding affinity ($<1$~nM) without any medicinal chemistry optimization. Collectively, these results demonstrate the practical value of DrugLens in supporting affinity-driven decision-making across diverse drug discovery programs.

\FloatBarrier
\section{Conclusion}

We revisited a fundamental assumption in protein--ligand affinity ranking: the use of a shared scoring metric across all protein targets. Our theoretical analysis showed that increasing target heterogeneity fundamentally limits the effectiveness of a shared metric, motivating the need for target-aware scoring. Based on this insight, we proposed DrugLens, which preserves a shared Lorentz representation space while learning lightweight target-aware metrics through target-conditioned adaptation. Extensive experiments demonstrated consistent improvements in affinity ranking, activity-cliff prediction, and few-shot adaptation to previously unseen targets. More broadly, our results suggest that future retrieval models may benefit not only from learning better representations, but also from learning target-aware metrics that better capture heterogeneous ranking preferences.

\section*{Acknowledgments}
This work is supported by Innovative Drug Research and Development-National Science and Technology Major Project (No.2025ZD1802501), the National Natural Science Foundation of China (NSFC) No. 62506193, Wuxi Research Institute of Applied Technologies, Tsinghua University under Grant 20242001120, and Beijing Frontier Research Center for Biological Structure Fundings.

\bibliographystyle{unsrtnat}
\bibliography{references}

\clearpage
\appendix
\section{Implementation and Training Details}
\label{app:implementation_training}

\subsection{Multimodal Encoders and Lorentz Mapping}
\label{app:encoder_mapping}

For assay $\mathcal A_i$, the structural pocket input
$x_i^{\mathrm{poc}}$ and ligand input
$x_{ij}^{\mathrm{mol}}$ contain atom types, coordinates, pairwise
distances, and edge features. The sequence input is
\[
  S_i=(s_{i1},\ldots,s_{iT_i}).
\]

The pocket and ligand branches use Uni-Mol 3D encoders initialized
from pretrained molecular and pocket checkpoints. The sequence
branch uses ESM-2 with 35 million parameters. Let
$\bar e_i^{\mathrm{poc}}$,
$\bar e_{ij}^{\mathrm{mol}}$, and
$\bar e_i^{\mathrm{seq}}$
denote their respective encoder outputs. The representations supplied
to the Lorentz mapping are
\begin{equation}
\begin{aligned}
  e_i^{\mathrm{poc}}
  &=
  \exp(\alpha_{\mathrm{poc}})
  P_{\mathrm{poc}}
  \left(
    \bar e_i^{\mathrm{poc}}
  \right),\\
  e_{ij}^{\mathrm{mol}}
  &=
  \exp(\alpha_{\mathrm{mol}})
  P_{\mathrm{mol}}
  \left(
    \bar e_{ij}^{\mathrm{mol}}
  \right),\\
  e_i^{\mathrm{seq}}
  &=
  \exp(\alpha_{\mathrm{seq}})
  P_{\mathrm{seq}}
  \left(
    \bar e_i^{\mathrm{seq}}
  \right),
\end{aligned}
\label{eq:app_projected_embeddings}
\end{equation}
where each $P_{\cdot}$ is a modality-specific projection layer and
the $\alpha_{\cdot}$ are learnable scaling parameters. The projected
dimension is $n=128$.

Let
\begin{equation}
  o
  =
  \left(
    \frac{1}{\sqrt{\kappa}},
    0,\ldots,0
  \right)
\end{equation}
denote the Lorentz origin. Identifying each
$e\in\mathbb R^n$ with the tangent vector $(0,e)\in
T_o\mathbb H_\kappa^n$, the hyperbolic representations are
\begin{equation}
\begin{aligned}
  h_i^{\mathrm{poc}}
  &=
  \exp_o^\kappa
  \left(e_i^{\mathrm{poc}}\right),\\
  h_{ij}^{\mathrm{mol}}
  &=
  \exp_o^\kappa
  \left(e_{ij}^{\mathrm{mol}}\right),\\
  h_i^{\mathrm{seq}}
  &=
  \exp_o^\kappa
  \left(e_i^{\mathrm{seq}}\right).
\end{aligned}
\label{eq:app_hyperbolic_embeddings}
\end{equation}
The pocket Euclidean representation
$e_i^{\mathrm{poc}}$, rather than an individual
pocket--ligand pair representation, is used to condition the metric
head.

\subsection{Target-Conditioned Metric Construction}
\label{app:metric_implementation}

The metric head is a two-layer MLP with hidden dimension $512$,
LayerNorm, and SiLU activations. It receives
$e_i^{\mathrm{poc}}$ and predicts $K$ raw spatial directions
\begin{equation}
  \widetilde B_i
  =
  \left[
    \widetilde b_{i1},
    \ldots,
    \widetilde b_{iK}
  \right]
  \in\mathbb R^{n\times K}
\end{equation}
and $K$ raw log-eigenvalues
$\widetilde a_{i1},\ldots,\widetilde a_{iK}$.
The main DrugLens model uses $K=1$. The log-eigenvalue output
projection is initialized to zero so that training starts from the
identity metric.

For $K=1$, the raw spatial direction is normalized at the Lorentz
origin:
\begin{equation}
  \overline b_{i1}
  =
  \frac{
    \widetilde b_{i1}
  }{
    \|\widetilde b_{i1}\|_2+\epsilon
  }.
\end{equation}
For $K>1$, the columns of $\widetilde B_i$ are orthonormalized by a
QR decomposition:
\begin{equation}
  \overline B_i
  =
  \operatorname{QR}
  \left(
    \widetilde B_i
  \right).
  \label{eq:app_origin_qr}
\end{equation}
Each spatial direction is lifted to
$T_o\mathbb H_\kappa^n$ by adding a zero time component:
\begin{equation}
  q_{o,ir}
  =
  \left(
    0,\overline b_{ir}
  \right).
\end{equation}
It is then parallel transported to the pocket embedding:
\begin{equation}
  \widehat q_{ir}
  =
  \operatorname{PT}_{o\rightarrow h_i^{\mathrm{poc}}}
  \left(q_{o,ir}\right),
\end{equation}
followed by Lorentz normalization:
\begin{equation}
  q_{ir}
  =
  \frac{
    \widehat q_{ir}
  }{
    \sqrt{
      \langle
        \widehat q_{ir},
        \widehat q_{ir}
      \rangle_L+\epsilon
    }
  }.
  \label{eq:app_transported_axis}
\end{equation}
Thus,
\begin{equation}
  q_{ir}
  \in
  T_{h_i^{\mathrm{poc}}}\mathbb H_\kappa^n,
  \qquad
  \langle q_{ir},q_{is}\rangle_L
  \approx
  \delta_{rs}.
\end{equation}

The metric strengths are
\begin{equation}
  a_{ir}
  =
  a_{\max}
  \tanh
  \left(
    \widetilde a_{ir}
  \right),
  \qquad
  \rho_{ir}
  =
  \exp(a_{ir}),
  \label{eq:app_bounded_eigenvalues}
\end{equation}
where $a_{\max}=1$ in the reported experiments. Consequently,
\[
  \rho_{ir}\in[e^{-1},e].
\]

For ligand $j$ in assay $\mathcal A_i$, define
\begin{equation}
  v_{ij}
  =
  \operatorname{Log}_{h_i^{\mathrm{poc}}}
  \left(
    h_{ij}^{\mathrm{mol}}
  \right).
\end{equation}
The implemented rank-$K$ distance is
\begin{equation}
\begin{aligned}
  D_{A_i}^2(i,j)
  ={}&
  \langle v_{ij},v_{ij}\rangle_L\\
  &+
  \sum_{r=1}^{K}
  (\rho_{ir}-1)
  \langle v_{ij},q_{ir}\rangle_L^2.
\end{aligned}
\label{eq:app_exact_metric_distance}
\end{equation}
The corresponding score is
\begin{equation}
  s_{ij}^{\mathrm{poc}}
  =
  -D_{A_i}^2(i,j).
\end{equation}
All ligands belonging to assay $\mathcal A_i$ share
$\{q_{ir},\rho_{ir}\}_{r=1}^{K}$.

\subsection{Exact Backbone Objectives}
\label{app:exact_objectives}

For the pocket branch, the logit is
\begin{equation}
  \ell_{ij}^{\mathrm{poc}}
  =
  -
  \frac{
    D_{A_i}^2(i,j)
  }{
    \tau_{\mathrm{metric}}
  },
  \qquad
  \tau_{\mathrm{metric}}=0.07.
  \label{eq:app_pocket_logit}
\end{equation}
Writing
\[
  h_i^{\mathrm{seq}}
  =
  \left(
    h_{i,0}^{\mathrm{seq}},
    \widetilde h_i^{\mathrm{seq}}
  \right),
  \qquad
  h_{ij}^{\mathrm{mol}}
  =
  \left(
    h_{ij,0}^{\mathrm{mol}},
    \widetilde h_{ij}^{\mathrm{mol}}
  \right),
\]
the sequence branch retains the backbone logit
\begin{equation}
  \ell_{ij}^{\mathrm{seq}}
  =
  \sigma_{\mathrm{seq}}
  \left\langle
    \widetilde h_i^{\mathrm{seq}},
    \widetilde h_{ij}^{\mathrm{mol}}
  \right\rangle_E,
  \label{eq:app_sequence_logit}
\end{equation}
where $\sigma_{\mathrm{seq}}$ is the learned logit scale.

\paragraph{Masked bidirectional contrastive loss.}
For a branch
$u\in\{\mathrm{poc},\mathrm{seq}\}$, let
$\mathcal P_i$ denote the direct positive ligands for assay
$\mathcal A_i$. For assays containing multiple ligands, candidates
with measured activity below $5$ are excluded from the direct
positive term.

Let
$M_{ij}^{u\rightarrow\mathrm{mol}}\in\{0,1\}$
and
$M_{rk}^{\mathrm{mol}\rightarrow u}\in\{0,1\}$
denote the valid-pair masks used to remove invalid in-batch
negatives. The two directions are
\begin{equation}
\begin{aligned}
  \mathcal L_i^{u\rightarrow\mathrm{mol}}
  =
  -
  \frac{1}{|\mathcal P_i|}
  \sum_{k\in\mathcal P_i}
  \log
  \frac{
    \exp\left(
      \ell_{ik}^{u}
    \right)
  }{
    \displaystyle
    \sum_j
    M_{ij}^{u\rightarrow\mathrm{mol}}
    \exp\left(
      \ell_{ij}^{u}
    \right)
  },
\end{aligned}
\label{eq:app_masked_query_to_ligand}
\end{equation}
and
\begin{equation}
\begin{aligned}
  \mathcal L_i^{\mathrm{mol}\rightarrow u}
  =
  -
  \frac{1}{|\mathcal P_i|}
  \sum_{k\in\mathcal P_i}
  \log
  \frac{
    \exp\left(
      \ell_{ik}^{u}
    \right)
  }{
    \displaystyle
    \sum_r
    M_{rk}^{\mathrm{mol}\rightarrow u}
    \exp\left(
      \ell_{rk}^{u}
    \right)
  }.
\end{aligned}
\label{eq:app_masked_ligand_to_query}
\end{equation}
The assay-balanced contrastive loss is
\begin{equation}
  \mathcal L_{\mathrm{cont}}^{u}
  =
  \sum_i
  \frac{1}{\sqrt{L_i}}
  \left(
    \mathcal L_i^{u\rightarrow\mathrm{mol}}
    +
    \mathcal L_i^{\mathrm{mol}\rightarrow u}
  \right).
  \label{eq:app_exact_contrastive}
\end{equation}

\paragraph{Gap-aware listwise ranking loss.}
Let $\pi_i(k)$ denote the ligand at zero-indexed rank $k$ after
sorting assay $\mathcal A_i$ in decreasing order of measured
activity. Define the remaining set
\begin{equation}
  \mathcal R_{i,k}
  =
  \{
    \pi_i(k),
    \pi_i(k+1),
    \ldots,
    \pi_i(L_i-1)
  \}.
\end{equation}
The implementation ignores near-tied measurements using
\begin{equation}
  \delta
  =
  \log_{10}3.
  \label{eq:app_affinity_gap}
\end{equation}
The eligible comparison set is
\begin{equation}
\begin{aligned}
  \mathcal C_{i,k}
  =
  \{\pi_i(k)\}
  \cup
  \Bigl\{
    j\in\mathcal R_{i,k}:
    y_{i,\pi_i(k)}-y_{ij}
    \ge
    \delta
  \Bigr\}.
\end{aligned}
\label{eq:app_gap_mask}
\end{equation}
For either branch $u$, the implemented listwise loss is
\begin{equation}
\begin{aligned}
  \mathcal L_{\mathrm{rank}}^{u}
  =
  -
  \sum_i
  \frac{1}{\sqrt{L_i}}
  \sum_{k=0}^{L_i-1}
  \frac{1}{\log(k+2)}
  \log
  \frac{
    \exp\left(
      \ell_{i,\pi_i(k)}^{u}
    \right)
  }{
    \displaystyle
    \sum_{j\in\mathcal C_{i,k}}
    \exp\left(
      \ell_{ij}^{u}
    \right)
  }.
\end{aligned}
\label{eq:app_exact_listwise}
\end{equation}
Terms without a valid lower-activity comparison are omitted. The
contrastive and ranking terms are summed directly:
\begin{equation}
  \mathcal L_{\mathrm{cr}}^{u}
  =
  \mathcal L_{\mathrm{cont}}^{u}
  +
  \mathcal L_{\mathrm{rank}}^{u}.
\end{equation}

\paragraph{Intra-assay heterogeneity regularization.}
Following HypSeek~\cite{wangLearningProteinLigand2026}, we additionally retain the
intra-assay heterogeneity regularizer for the pocket branch. Let
$\mathcal H_i$ denote the active ligands in assay $\mathcal A_i$
that satisfy the corresponding validity mask, and define
\begin{equation}
  C_{\mathrm{het}}
  =
  \sum_i
  \mathbb I
  \left[
    \mathcal H_i\neq\varnothing
  \right].
  \label{eq:appendix_heterogeneity_assay_count}
\end{equation}
For each $j\in\mathcal H_i$, its score is normalized over the
eligible active ligands from the same assay:
\begin{equation}
  \pi_{ij}^{\mathrm{poc}}
  =
  \frac{
    \exp\left(\ell_{ij}^{\mathrm{poc}}\right)
  }{
    \displaystyle
    \sum_{k\in\mathcal H_i}
    \exp\left(\ell_{ik}^{\mathrm{poc}}\right)
  }.
  \label{eq:appendix_heterogeneity_probability}
\end{equation}
The heterogeneity regularizer is
\begin{equation}
  R_{\mathrm{het}}
  =
  -
  \frac{1}{\max(C_{\mathrm{het}},1)}
  \sum_{i:\mathcal H_i\neq\varnothing}
  \sum_{j\in\mathcal H_i}
  w_{ij}
  \log
  \pi_{ij}^{\mathrm{poc}},
  \label{eq:appendix_heterogeneity_regularizer}
\end{equation}
where $w_{ij}\geq 0$ is the rank-dependent ligand weight inherited
from HypSeek. Assays without an eligible active ligand do not
contribute to the regularizer.

\subsection{Elliptical Cone Supervision}
\label{app:elliptical_cone}

For each assay, the cone axis is the tangent direction pointing away
from the Lorentz origin:
\begin{equation}
  c_i
  =
  -
  \frac{
    \operatorname{Log}_{h_i^{\mathrm{poc}}}(o)
  }{
    \left\|
      \operatorname{Log}_{h_i^{\mathrm{poc}}}(o)
    \right\|_L
  }.
  \label{eq:app_cone_axis}
\end{equation}
For tangent vectors
$a,b\in T_{h_i^{\mathrm{poc}}}\mathbb H_\kappa^n$, define
\begin{equation}
  \langle a,b\rangle_{A_i}
  =
  \langle a,A_i b\rangle_L.
\end{equation}
The metricized cone angle is
\begin{equation}
  \phi_{A_i}(v_{ij},c_i)
  =
  \arccos
  \frac{
    \langle v_{ij},c_i\rangle_{A_i}
  }{
    \sqrt{
      \langle v_{ij},v_{ij}\rangle_{A_i}
    }
    \sqrt{
      \langle c_i,c_i\rangle_{A_i}
    }
  }.
  \label{eq:app_metric_cone_angle}
\end{equation}

Cone supervision is applied only to active ligands:
\begin{equation}
  \mathcal S_i
  =
  \{j:y_{ij}\ge5\},
  \qquad
  M_i
  =
  |\mathcal S_i|,
  \qquad
  N_{\mathrm{act}}
  =
  \sum_i M_i.
\end{equation}
The implemented radial loss is
\begin{equation}
\begin{aligned}
  \mathcal L_{\mathrm{rad}}
  =
  \frac{1}{\sqrt{N_{\mathrm{act}}}}
  \sum_{i:M_i>0}
  \frac{1}{\sqrt{M_i}}
  \sum_{j\in\mathcal S_i}
  \left[
    D_{A_i}(i,j)-r_{ij}
  \right]_+,
\end{aligned}
\label{eq:app_radial_cone}
\end{equation}
and the angular loss is
\begin{equation}
\begin{aligned}
  \mathcal L_{\mathrm{ang}}
  =
  \frac{1}{\sqrt{N_{\mathrm{act}}}}
  \sum_{i:M_i>0}
  \frac{1}{\sqrt{M_i}}
  \sum_{j\in\mathcal S_i}
  \left[
    \phi_{A_i}(v_{ij},c_i)
    -
    \eta_{ij}\omega_i
  \right]_+.
\end{aligned}
\label{eq:app_angular_cone}
\end{equation}
The complete cone term is
\begin{equation}
  \mathcal L_{\mathrm{cone}}
  =
  \lambda_{\mathrm{rad}}
  \mathcal L_{\mathrm{rad}}
  +
  \lambda_{\mathrm{ang}}
  \mathcal L_{\mathrm{ang}}.
\end{equation}

\subsection{Metric Regularization}
\label{app:metric_regularization}

Let
\[
  Q_i
  =
  [q_{i1},\ldots,q_{iK}]
\]
and let
\[
  G_L
  =
  \operatorname{diag}(-1,1,\ldots,1)
\]
be the ambient Lorentz metric matrix. The metric regularizer is
\begin{equation}
\begin{aligned}
  \mathcal L_{\mathrm{metric}}
  ={}&
  \lambda_{\mathrm{id}}
  \mathbb E_i
  \left[
    \|a_i\|_2^2
  \right]\\
  &+
  \lambda_{\mathrm{orth}}
  \mathbb E_i
  \left[
    \|Q_i^\top G_LQ_i-I\|_F^2
  \right]\\
  &+
  \lambda_{\mathrm{vol}}
  R_{\mathrm{vol}}(a)\\
  &+
  \lambda_{\mathrm{tgt}}
  \mathbb E_{i,r}
  \left[
    \left\langle
      h_i^{\mathrm{poc}},
      q_{ir}
    \right\rangle_L^2
  \right].
\end{aligned}
\label{eq:app_metric_regularizer}
\end{equation}
The four terms regularize deviation from the identity metric,
Lorentz orthogonality, metric volume, and tangent-space validity,
respectively. The reported configuration uses
\begin{equation}
  \lambda_{\mathrm{id}}=10^{-3},
  \qquad
  \lambda_{\mathrm{orth}}=10^{-2},
  \qquad
  \lambda_{\mathrm{vol}}=10^{-4},
  \qquad
  \lambda_{\mathrm{tgt}}=10^{-2}.
\end{equation}
No additional $L_1$ penalty is applied to $a_i$.

\subsection{Complete Objective and Optimization}
\label{app:optimization}

The complete loss implemented by the training code is
\begin{equation}
\begin{aligned}
  \mathcal L_{\mathrm{total}}
  ={}&
  \lambda_{\mathrm{HCC}}
  \left(
    \alpha_{\mathrm{poc}}
    \mathcal L_{\mathrm{cr}}^{\mathrm{poc}}
    +
    \alpha_{\mathrm{seq}}
    \mathcal L_{\mathrm{cr}}^{\mathrm{seq}}
  \right)\\
  &+
  \gamma_{\mathrm{cone}}
  \mathcal L_{\mathrm{cone}}
  +
  \lambda_{\mathrm{het}}
  R_{\mathrm{het}}\\
  &+
  \lambda_{\mathrm{angu}}
  R_{\mathrm{ang}}
  +
  \lambda_{\mathrm{metric}}
  \mathcal L_{\mathrm{metric}}.
\end{aligned}
\label{eq:app_complete_objective}
\end{equation}
For the reported main experiments,
\begin{equation}
\begin{gathered}
  \lambda_{\mathrm{HCC}}=1,
  \qquad
  \alpha_{\mathrm{poc}}
  =
  \alpha_{\mathrm{seq}}
  =
  1,\\
  \gamma_{\mathrm{cone}}=0.04,
  \qquad
  \lambda_{\mathrm{het}}
  =
  \lambda_{\mathrm{angu}}
  =
  0.1,\\
  \lambda_{\mathrm{metric}}=1.
\end{gathered}
\end{equation}
When the elliptical metric cone is enabled, the implementation sets
$R_{\mathrm{ang}}=0$. Therefore, the active terms in the reported
configuration are the two branch-specific contrastive/ranking
objectives, the elliptical cone loss, $R_{\mathrm{het}}$, and
$\mathcal L_{\mathrm{metric}}$.

DrugLens is trained for $50$ epochs using Adam with learning rate
$10^{-4}$,
$(\beta_1,\beta_2)=(0.9,0.999)$,
$\epsilon=10^{-8}$,
and zero weight decay. We use polynomial learning-rate decay with a
warmup ratio of $0.06$, fp16 training, and gradient clipping at
$1.0$. The Lorentz curvature is learnable, initialized at $1$, and
constrained to $[0.1,10]$ in log space.

Each distributed process samples $24$ assays per iteration and at
most $16$ measured ligands from each assay. Four A100 GPUs are used for
each random seed. For each seed, model parameters from epochs
$41$--$50$ are averaged before evaluation.

\subsection{Inference and Evaluation}
\label{app:inference}

Although the sequence branch contributes auxiliary supervision
during training, the reported JACS, MERCK, and Hermite inference
pipeline uses only the pocket-conditioned metric score:
\begin{equation}
  s_{ij}^{\mathrm{poc}}
  =
  -D_{A_i}^2(i,j).
\end{equation}
Parameter averaging over epochs $41$--$50$ is conducted separately for each
seed; multi-seed score ensembles are constructed afterward.

\subsection{Few-Shot Rank-Four Metric Expansion}
\label{app:fewshot_metric_expansion}

\paragraph{Initialization from the pretrained rank-one metric.}
The few-shot adapter is initialized from the same rank-one DrugLens
checkpoint used for zero-shot inference; we do not pretrain a
separate rank-four model. Given the projected representation of the
new target pocket, the pretrained metric head is evaluated once:
\begin{equation}
  \left(
    \widetilde b_t^{(1)},
    \widetilde a_t^{(1)}
  \right)
  =
  H_{\mathrm{metric}}^{(1)}
  \left(
    e_t^{\mathrm{poc}}
  \right),
  \label{eq:app_fewshot_k1_initialization}
\end{equation}
where
\begin{equation}
  \widetilde b_t^{(1)}
  \in
  \mathbb R^{n\times1},
  \qquad
  \widetilde a_t^{(1)}
  \in
  \mathbb R.
\end{equation}
The shared metric-head network is used only to generate this
pocket-specific initialization and is not updated during adaptation.

We augment the rank-one output with three additional raw directions:
\begin{equation}
  \widetilde B_t^{(4,0)}
  =
  \left[
    \widetilde b_t^{(1)},
    \sigma_0 R_t
  \right],
  \qquad
  R_t
  \sim
  \mathcal N
  \left(
    0,I
  \right),
  \label{eq:app_fewshot_basis_initialization}
\end{equation}
and initialize the corresponding raw log-eigenvalues by
\begin{equation}
  \widetilde a_t^{(4,0)}
  =
  \left[
    \widetilde a_t^{(1)},0,0,0
  \right].
  \label{eq:app_fewshot_eigenvalue_initialization}
\end{equation}
The reported experiments use
\begin{equation}
  \sigma_0=0.02.
\end{equation}

\paragraph{Tangent metric construction.}
At each adaptation step, the four raw directions are orthogonalized:
\begin{equation}
  \overline B_t
  =
  \operatorname{QR}
  \left(
    \widetilde B_t^{(4)}
  \right)
  =
  \left[
    \overline b_{t,1},
    \ldots,
    \overline b_{t,4}
  \right].
  \label{eq:app_fewshot_qr}
\end{equation}
Each direction is lifted to the tangent space at the Lorentz origin,
parallel transported to the target pocket embedding, and
Lorentz-normalized:
\begin{equation}
  q_{o,t,r}
  =
  \left(
    0,\overline b_{t,r}
  \right),
\end{equation}
\begin{equation}
  \widehat q_{t,r}
  =
  \operatorname{PT}_{o\rightarrow h_t^{\mathrm{poc}}}
  \left(
    q_{o,t,r}
  \right),
\end{equation}
\begin{equation}
  q_{t,r}
  =
  \frac{
    \widehat q_{t,r}
  }{
    \sqrt{
      \langle
        \widehat q_{t,r},
        \widehat q_{t,r}
      \rangle_L+\epsilon
    }
  }.
  \label{eq:app_fewshot_transported_basis}
\end{equation}
Consequently,
\begin{equation}
  q_{t,r}
  \in
  T_{h_t^{\mathrm{poc}}}
  \mathbb H_\kappa^n,
  \qquad
  \langle q_{t,r},q_{t,s}\rangle_L
  \approx
  \delta_{rs}.
\end{equation}

The metric strengths are parameterized by
\begin{equation}
  a_{t,r}
  =
  a_{\max}
  \tanh
  \left(
    \widetilde a_{t,r}
  \right),
  \qquad
  \rho_{t,r}
  =
  \exp(a_{t,r}).
  \label{eq:app_fewshot_metric_strength}
\end{equation}
The resulting pocket-specific metric is
\begin{equation}
  A_t^{(4)}
  =
  I+
  \sum_{r=1}^{4}
  \left(
    \rho_{t,r}-1
  \right)
  q_{t,r}\otimes_L q_{t,r}.
  \label{eq:app_fewshot_rank_four_metric}
\end{equation}

For candidate ligand $j$, define its pocket-centered displacement
\begin{equation}
  v_{t,j}
  =
  \operatorname{Log}_{h_t^{\mathrm{poc}}}
  \left(
    h_{t,j}^{\mathrm{mol}}
  \right).
\end{equation}
The adapted squared distance is
\begin{equation}
\begin{aligned}
  D_{A_t^{(4)}}^2(t,j)
  ={}&
  \langle v_{t,j},v_{t,j}\rangle_L\\
  &+
  \sum_{r=1}^{4}
  \left(
    \rho_{t,r}-1
  \right)
  \langle v_{t,j},q_{t,r}\rangle_L^2,
\end{aligned}
\label{eq:app_fewshot_metric_distance}
\end{equation}
and ligands are ranked using
\begin{equation}
  s_{t,j}
  =
  -D_{A_t^{(4)}}^2(t,j).
  \label{eq:app_fewshot_metric_score}
\end{equation}

For the three newly introduced components,
\begin{equation}
  \widetilde a_{t,r}^{(0)}
  =
  0
  \quad\Longrightarrow\quad
  a_{t,r}^{(0)}=0
  \quad\Longrightarrow\quad
  \rho_{t,r}^{(0)}=1,
  \qquad
  r=2,3,4.
\end{equation}
Their initial contribution to
Eq.~\eqref{eq:app_fewshot_metric_distance} is therefore zero.
Accordingly, the expanded adapter initially recovers the pretrained
rank-one metric score up to numerical precision, while adding three
directions that can be activated by the few-shot observations.

\paragraph{Trainable parameters.}
All shared model components are frozen during metric adaptation,
including the pocket, ligand, and sequence encoders; the
modality-specific projectors; the Lorentz representations and
curvature; and the pretrained metric-head MLP. The only optimized
variables are the explicit pocket-specific tensors
\begin{equation}
  \widetilde B_t^{(4)}
  \in
  \mathbb R^{n\times4},
  \qquad
  \widetilde a_t^{(4)}
  \in
  \mathbb R^4.
\end{equation}
Their total number of trainable scalars is
\begin{equation}
  4n+4.
\end{equation}
For the representation dimension $n=128$, this gives
\begin{equation}
  4\times128+4=516
\end{equation}
trainable parameters.

\paragraph{Adaptation objective.}
Let
\[
  \mathcal D_t^{(n)}
  =
  \{(m_j,y_j)\}_{j=1}^{n}
\]
be the measured few-shot ligand set, and define the affinity-ordered
pairs
\begin{equation}
  \mathcal P_t^{(n)}
  =
  \left\{
    (a,b):
    y_a>y_b
  \right\}.
\end{equation}
The implementation optimizes a temperature-scaled weighted pairwise
ranking objective:
\begin{equation}
  \mathcal L_{\mathrm{pair}}
  =
  \frac{1}{Z_t}
  \sum_{(a,b)\in\mathcal P_t^{(n)}}
  w_{a,b}^{\mathrm{lin}}\,
  \ell_{\mathrm{pair}}
  \left(
    \frac{
      s_{t,a}-s_{t,b}
    }{
      \tau_{\mathrm{rank}}
    }
  \right),
  \label{eq:app_fewshot_pairwise_loss}
\end{equation}
where $w_{a,b}^{\mathrm{lin}}$ denotes the linear pair-weighting
scheme, $Z_t$ is its normalization constant, and
$\tau_{\mathrm{rank}}$ is the ranking temperature.

To prevent overfitting, the adapted raw parameters are regularized
toward their pocket-specific initialization:
\begin{equation}
\begin{aligned}
  \mathcal L_{\mathrm{init}}
  ={}&
  \left\|
    \widetilde B_t^{(4)}
    -
    \widetilde B_t^{(4,0)}
  \right\|_F^2\\
  &+
  \left\|
    \widetilde a_t^{(4)}
    -
    \widetilde a_t^{(4,0)}
  \right\|_2^2.
\end{aligned}
\label{eq:app_fewshot_initialization_regularizer}
\end{equation}
The complete adaptation objective is
\begin{equation}
  \mathcal L_{\mathrm{adapt}}
  =
  \mathcal L_{\mathrm{pair}}
  +
  \lambda_{\mathrm{init}}
  \mathcal L_{\mathrm{init}}.
  \label{eq:app_fewshot_adaptation_objective}
\end{equation}
No pointwise affinity-regression loss is used in the reported
configuration.

\paragraph{Optimization settings.}
The reported rank-four adapter corresponds to the
\texttt{k4\_linear\_t25\_lr02} configuration:
\begin{equation}
\begin{gathered}
  K=4,
  \qquad
  \text{optimization steps}=2200,\\
  \text{learning rate}=0.02,
  \qquad
  \lambda_{\mathrm{init}}=10^{-3},\\
  \tau_{\mathrm{rank}}=0.25,
  \qquad
  \text{pair weighting}=\text{linear}.
\end{gathered}
\end{equation}
The regression-loss weight is set to zero.

\FloatBarrier
\section{Characterization of the Optimal Metric Axis}
\label{app:metric_axis_characterization}

This section provides a fixed-representation characterization of the
rank-one metric axis. The result is not used as an explicit training
algorithm; rather, it explains which direction the target-conditioned
metric head is encouraged to recover through ranking supervision.

Consider a fixed target $p$ and an affinity-ordered ligand pair
$(a,b)$ satisfying
\[
  y_{p,a}>y_{p,b},
\]
where ligand $a$ is the stronger binder. Let
\[
  v_{p,a},
  v_{p,b}
  \in
  T_p\mathbb H_\kappa^n
\]
denote their target-centered tangent displacements. Since the
DrugLens score is the negative metric distance, a correct ordering
requires
\begin{equation}
  D_{A_p}^2(v_{p,b})
  -
  D_{A_p}^2(v_{p,a})
  >
  0.
  \label{eq:app_desired_pairwise_gap}
\end{equation}

For the rank-one metric
\[
  A_p
  =
  I+
  (\rho_p-1)q_pq_p^\top,
\]
the target-specific correction to this pairwise gap is
\begin{equation}
\begin{aligned}
  \Delta_{p,a,b}(q_p,\rho_p)
  =
  (\rho_p-1)
  \Big[
    \langle v_{p,b},q_p\rangle_L^2
    -
    \langle v_{p,a},q_p\rangle_L^2
  \Big].
\end{aligned}
\label{eq:app_pairwise_rank_one_gain}
\end{equation}

Let $\mathcal P_p$ denote the affinity-ordered ligand pairs for target
$p$, and let $w_{a,b}\ge0$ be optional pair weights. Define the
target-specific signed-scatter matrix
\begin{equation}
  S_p
  =
  \sum_{(a,b)\in\mathcal P_p}
  w_{a,b}
  \left(
    v_{p,b}v_{p,b}^\top
    -
    v_{p,a}v_{p,a}^\top
  \right).
  \label{eq:app_signed_scatter}
\end{equation}
Under the orthonormal tangent coordinates introduced in
Section 4.1, the aggregate
rank-one margin contribution becomes
\begin{equation}
  J_p(q,\rho)
  =
  (\rho-1)q^\top S_pq,
  \qquad
  \|q\|_2=1.
  \label{eq:app_signed_margin_surrogate}
\end{equation}

The following result characterizes its optimizer.

\begin{theorem}[Optimal rank-one axis under signed margin]
\label{thm:optimal_rank_one_axis}
Let $\lambda_{\max}$ and $\lambda_{\min}$ denote the largest and
smallest eigenvalues of $S_p$, with corresponding unit eigenvectors
$u_{\max}$ and $u_{\min}$. Suppose
\begin{equation}
  \rho
  \in
  \left[
    e^{-a_{\max}},
    e^{a_{\max}}
  \right].
\end{equation}
Define
\begin{equation}
  c_{+}
  =
  e^{a_{\max}}-1,
  \qquad
  c_{-}
  =
  1-e^{-a_{\max}}.
\end{equation}
Then
\begin{equation}
\begin{aligned}
  \max_{\|q\|_2=1,\ \rho}
  J_p(q,\rho)
  =
  \max
  \Big\{
    c_{+}\max(\lambda_{\max},0),\,
    c_{-}\max(-\lambda_{\min},0)
  \Big\}.
\end{aligned}
\label{eq:app_optimal_signed_margin}
\end{equation}

If
\[
  c_{+}\max(\lambda_{\max},0)
  \ge
  c_{-}\max(-\lambda_{\min},0),
\]
an optimizer is
\begin{equation}
  q^\star=u_{\max},
  \qquad
  \rho^\star=e^{a_{\max}}.
  \label{eq:app_stretching_solution}
\end{equation}
Otherwise, an optimizer is
\begin{equation}
  q^\star=u_{\min},
  \qquad
  \rho^\star=e^{-a_{\max}}.
  \label{eq:app_compression_solution}
\end{equation}
\end{theorem}

\begin{proof}
For every unit vector $q$, the Rayleigh quotient satisfies
\begin{equation}
  \lambda_{\min}
  \le
  q^\top S_pq
  \le
  \lambda_{\max}.
  \label{eq:app_rayleigh_interval}
\end{equation}

First consider $\rho\ge1$. Then
\[
  \rho-1
  \in
  [0,c_{+}],
\]
so the largest achievable value is obtained by choosing the largest
nonnegative Rayleigh quotient:
\begin{equation}
  \max_{\|q\|_2=1,\ 1\le\rho\le e^{a_{\max}}}
  J_p(q,\rho)
  =
  c_{+}\max(\lambda_{\max},0).
  \label{eq:app_positive_branch}
\end{equation}
When $\lambda_{\max}>0$, this value is attained by
$q=u_{\max}$ and $\rho=e^{a_{\max}}$.

Next consider $\rho\le1$. In this case,
\[
  \rho-1
  \in
  [-c_{-},0].
\]
A negative coefficient is maximized by pairing it with the most
negative Rayleigh quotient, yielding
\begin{equation}
  \max_{\|q\|_2=1,\ e^{-a_{\max}}\le\rho\le1}
  J_p(q,\rho)
  =
  c_{-}\max(-\lambda_{\min},0).
  \label{eq:app_negative_branch}
\end{equation}
When $\lambda_{\min}<0$, this value is attained by
$q=u_{\min}$ and $\rho=e^{-a_{\max}}$.

Taking the larger value from the two branches proves
Eq.~\eqref{eq:app_optimal_signed_margin}.
\end{proof}

The theorem has a direct geometric interpretation. If
$S_p$ contains a dominant positive eigenmode, weaker ligands exhibit
larger projections along that direction, and stretching it
($\rho_p>1$) increases the desired ranking gaps. Conversely, a
dominant negative eigenmode indicates that stronger ligands project
more strongly onto that direction, in which case compressing it
($\rho_p<1$) improves the same gaps.

This characterization assumes fixed ligand and pocket embeddings.
In DrugLens, however, the embeddings evolve throughout training, and
constructing $S_p$ would require explicitly enumerating
affinity-ordered pairs for every target at every optimization step.
DrugLens therefore does not compute
$S_p$, $u_{\max}$, or $u_{\min}$ directly. Instead, the
target-conditioned metric head predicts $q_p$ and $\rho_p$ from the
pocket representation, while the ranking objectives provide the
supervision that encourages these outputs to align with informative
target-specific directions.

\FloatBarrier
\section{End-to-End Metric--Representation Analysis}
\label{app:end_to_end_metric_representation}

The shared-margin characterization in the main text is conditional on
the realized target-centered displacements. DrugLens is trained
end-to-end, however, so the representation backbone and the
target-conditioned metric head can co-adapt. This section makes the
corresponding distinction precise.

Our conclusions are structural rather than causal. We first show that
representation and metric effects are not separately identifiable from
quadratic scores alone. We then characterize when target-specific
metrics can be absorbed by one shared representation transformation and
extend the convex-hull margin analysis to jointly optimized
representations.

\subsection{Common Coordinates for End-to-End Representations}
\label{app:e2e_common_coordinates}

Let $\mathbb H_\kappa^d$ be the $d$-dimensional Lorentz hyperbolic
space with origin $o$, and let
$\mathsf P_{x\rightarrow y}:T_x\mathbb H_\kappa^d
\rightarrow T_y\mathbb H_\kappa^d$
denote parallel transport along the unique geodesic from $x$ to $y$.
Set
\[
    E:=T_o\mathbb H_\kappa^d .
\]
Let $\theta$ collect all parameters determining the pocket and ligand
representations. For target $p$ and ligand $m$, write
$h_p(\theta),h_m(\theta)\in\mathbb H_\kappa^d$ and define
\begin{equation}
    x_{p,m}(\theta)
    =
    \mathsf P_{h_p(\theta)\rightarrow o}
    \operatorname{Log}_{h_p(\theta)}
    \bigl(h_m(\theta)\bigr)
    \in E .
    \label{eq:e2e_reference_displacement}
\end{equation}
Since parallel transport is an isometry,
\begin{equation}
    \|x_{p,m}(\theta)\|_2
    =
    d_{\mathbb H}
    \bigl(h_p(\theta),h_m(\theta)\bigr).
    \label{eq:e2e_reference_norm}
\end{equation}

Let $\mathcal A_p$ be an SPD metric operator on
$T_{h_p(\theta)}\mathbb H_\kappa^d$. Its pullback to $E$ is
\begin{equation}
    A_p
    =
    \mathsf P_{h_p(\theta)\rightarrow o}
    \circ\mathcal A_p\circ
    \mathsf P_{o\rightarrow h_p(\theta)} .
    \label{eq:e2e_metric_pullback}
\end{equation}
The target-conditioned score can then be written exactly as
\begin{equation}
    s_{p,m}(\theta,A_p)
    =
    -\left\langle
      x_{p,m}(\theta),
      A_p x_{p,m}(\theta)
    \right\rangle .
    \label{eq:e2e_common_score}
\end{equation}
Hence all dependence on the learned representation is retained in
$x_{p,m}(\theta)$, while all target-specific measurement is expressed
through $A_p$. In what follows, adjoints and operator norms are taken
with respect to the Euclidean inner product on $E$.

\subsection{Metric--Representation Equivalence}
\label{app:e2e_gauge_equivalence}

The first result formalizes the score-level non-identifiability between
the representation and the metric.

\begin{theorem}[Congruence gauge invariance]
\label{thm:e2e_congruence_gauge}
Let $A_p\in\mathbb S_{++}(E)$ and let
$C_p:E\rightarrow E$ be invertible. Define
\begin{equation}
    \widetilde x=C_px,
    \qquad
    \widetilde A_p=C_p^{-*}A_pC_p^{-1},
    \label{eq:e2e_gauge_transform}
\end{equation}
where $C_p^{-*}:=(C_p^{-1})^*$. Then
\begin{equation}
    \left\langle
      \widetilde x,\widetilde A_p\widetilde x
    \right\rangle
    =
    \langle x,A_px\rangle
    \qquad
    \text{for every }x\in E .
    \label{eq:e2e_gauge_invariance}
\end{equation}
Conversely, if $\widetilde x=C_px$ and the equality above holds for
every $x$ in a subspace $U_p\subseteq E$, then
\begin{equation}
    \left\langle
      u,
      \bigl(C_p^*\widetilde A_pC_p-A_p\bigr)v
    \right\rangle
    =0
    \qquad
    \text{for all }u,v\in U_p .
    \label{eq:e2e_gauge_converse}
\end{equation}
In particular, if $U_p=E$, then
$\widetilde A_p=C_p^{-*}A_pC_p^{-1}$ is necessary as well as
sufficient.
\end{theorem}

\begin{proof}
For the forward direction,
\begin{align}
    \left\langle
      C_px,
      C_p^{-*}A_pC_p^{-1}C_px
    \right\rangle
    &=
    \left\langle
      C_px,C_p^{-*}A_px
    \right\rangle \\
    &=
    \langle x,A_px\rangle .
\end{align}
For the converse, let
$D=C_p^*\widetilde A_pC_p-A_p$. Then $D$ is self-adjoint and
$\langle x,Dx\rangle=0$ for every $x\in U_p$. For any
$u,v\in U_p$, the polarization identity gives
\begin{equation}
    4\langle u,Dv\rangle
    =
    \langle u+v,D(u+v)\rangle
    -
    \langle u-v,D(u-v)\rangle
    =0,
\end{equation}
which proves Eq.~\eqref{eq:e2e_gauge_converse}.
\end{proof}

\begin{corollary}[Score-level non-identifiability]
\label{cor:e2e_nonidentifiability}
Suppose an objective depends on the representations and metrics only
through the scores
$\{\langle x_{p,m},A_px_{p,m}\rangle\}_{p,m}$.
Then the simultaneous transformations in
Eq.~\eqref{eq:e2e_gauge_transform} leave every score, and therefore
the entire objective, unchanged. Consequently, the factorization into
$\{x_{p,m}\}$ and $\{A_p\}$ is not identifiable from score-based
supervision alone.
\end{corollary}

A particularly useful gauge absorbs the metric into a
target-conditioned representation deformation.

\begin{corollary}[Exact square-root absorption]
\label{cor:e2e_square_root_absorption}
For every $A_p\in\mathbb S_{++}(E)$, let
$B_p=A_p^{1/2}$ denote its unique positive-definite square root. Then
\begin{equation}
    \langle x,A_px\rangle
    =
    \|B_px\|_2^2
    \qquad
    \text{for every }x\in E .
    \label{eq:e2e_square_root_identity}
\end{equation}
Moreover, define the target-conditioned hyperbolic re-embedding
\begin{equation}
    \widetilde h_{p,m}
    =
    \operatorname{Exp}_{h_p}
    \left(
      \mathsf P_{o\rightarrow h_p}
      B_px_{p,m}
    \right).
    \label{eq:e2e_reembedding}
\end{equation}
Then
\begin{equation}
    d_{\mathbb H}
    \bigl(h_p,\widetilde h_{p,m}\bigr)^2
    =
    \langle x_{p,m},A_px_{p,m}\rangle .
    \label{eq:e2e_reembedding_score}
\end{equation}
Thus a target-aware metric is score-equivalent to an identity metric
after a target-conditioned deformation of the tangent representation.
\end{corollary}

\begin{proof}
Since $B_p$ is self-adjoint and $B_p^2=A_p$,
\begin{equation}
    \langle x,A_px\rangle
    =
    \langle B_px,B_px\rangle
    =
    \|B_px\|_2^2 .
\end{equation}
Parallel transport preserves norms, and the radial geodesic from
$h_p$ to $\operatorname{Exp}_{h_p}(w)$ has length $\|w\|_2$.
Therefore
\begin{align}
    d_{\mathbb H}
    \bigl(h_p,\widetilde h_{p,m}\bigr)^2
    &=
    \left\|
      \mathsf P_{o\rightarrow h_p}B_px_{p,m}
    \right\|_2^2 \\
    &=
    \|B_px_{p,m}\|_2^2 \\
    &=
    \langle x_{p,m},A_px_{p,m}\rangle .
\end{align}
\end{proof}

Corollary~\ref{cor:e2e_square_root_absorption} gives a precise
boundary on score-level attribution. End-to-end performance cannot be
uniquely decomposed into a representation contribution and a metric
contribution without additional interventions or structural
assumptions. This equivalence is target-wise, however, and does not
imply that all target metrics can be absorbed by one shared
representation transformation.

\subsection{When Can One Shared Representation Absorb All Metrics?}
\label{app:e2e_shared_absorption}

For each target $p$, define its realized displacement subspace
\begin{equation}
    U_p
    =
    \operatorname{span}
    \{x_{p,m}:m\in\mathcal M_p\}
    \subseteq E .
    \label{eq:e2e_support_subspace}
\end{equation}

\begin{theorem}[Criterion for shared absorption]
\label{thm:e2e_shared_absorption}
There exists a single invertible operator $C:E\rightarrow E$ such that
\begin{equation}
    \langle x,A_px\rangle
    =
    \|Cx\|_2^2
    \qquad
    \text{for every }p
    \text{ and every }x\in U_p
    \label{eq:e2e_shared_absorption_requirement}
\end{equation}
if and only if
\begin{equation}
    \langle u,(A_p-C^*C)v\rangle=0
    \qquad
    \text{for every }p
    \text{ and all }u,v\in U_p .
    \label{eq:e2e_shared_absorption_criterion}
\end{equation}
Equivalently,
\begin{equation}
    P_{U_p}A_pP_{U_p}
    =
    P_{U_p}C^*CP_{U_p}
    \quad\text{on }U_p ,
    \label{eq:e2e_compressed_agreement}
\end{equation}
where $P_{U_p}$ is the orthogonal projector onto $U_p$.

In particular, if $U_p=E$ for every target, then a shared absorption
exists if and only if
\begin{equation}
    A_p=C^*C
    \qquad
    \text{for every }p .
    \label{eq:e2e_full_support_absorption}
\end{equation}
Thus, under full-dimensional support, distinct target-specific metrics
cannot all be removed by one shared linear reparameterization.
\end{theorem}

\begin{proof}
Equation~\eqref{eq:e2e_shared_absorption_requirement} is equivalent to
\begin{equation}
    \langle x,(A_p-C^*C)x\rangle=0
    \qquad
    \text{for every }x\in U_p .
\end{equation}
Since $A_p-C^*C$ is self-adjoint, the polarization identity on $U_p$
shows that this quadratic-form equality is equivalent to
Eq.~\eqref{eq:e2e_shared_absorption_criterion}, and hence to
Eq.~\eqref{eq:e2e_compressed_agreement}. If $U_p=E$, the compressed
operator is the full operator, yielding
Eq.~\eqref{eq:e2e_full_support_absorption}.
\end{proof}

The criterion is stated on the realized linear support rather than only
on finitely many observed vectors. Two quadratic forms may agree on a
finite sample while differing on unobserved linear combinations.
Therefore target-wise score equivalence does not generally eliminate
the target-aware metric as a structural degree of freedom shared across
targets.

\subsection{End-to-End Shared-Margin Analysis}
\label{app:e2e_margin_analysis}

Let $\mathcal P$ be the finite target set, and let
$\mathcal C_p$ contain the observed ordered ligand pairs
$c=(a,b)$ satisfying $y_{p,a}>y_{p,b}$. Define
\begin{equation}
    N_{p,c}(\theta)
    =
    x_{p,b}(\theta)x_{p,b}(\theta)^*
    -
    x_{p,a}(\theta)x_{p,a}(\theta)^* .
    \label{eq:e2e_constraint_matrix}
\end{equation}
For a symmetric scoring operator $G$, the corresponding pairwise
margin is
\begin{equation}
    s_{p,a}-s_{p,b}
    =
    \langle G,N_{p,c}(\theta)\rangle_F .
    \label{eq:e2e_pair_margin}
\end{equation}

Let
\begin{equation}
    \mathbb B_F
    =
    \{G\in\mathbb S(E):\|G\|_F\le1\}.
    \label{eq:e2e_frobenius_ball}
\end{equation}
For a fixed representation $\theta$, define
\begin{align}
    \gamma_{\mathrm{sh}}(\theta)
    &=
    \max_{G\in\mathbb B_F}
    \min_{p\in\mathcal P,\;c\in\mathcal C_p}
    \langle G,N_{p,c}(\theta)\rangle_F,
    \label{eq:e2e_fixed_shared_margin}\\
    \gamma_{\mathrm{ta}}(\theta)
    &=
    \max_{\{G_p\in\mathbb B_F\}_{p\in\mathcal P}}
    \min_{p\in\mathcal P,\;c\in\mathcal C_p}
    \langle G_p,N_{p,c}(\theta)\rangle_F.
    \label{eq:e2e_fixed_target_margin}
\end{align}
The second quantity is an oracle target-aware envelope allowing an
arbitrary normalized symmetric operator per target; it is not a claim
that the rank-one DrugLens head realizes every $G_p$.

Define the pooled and target-specific constraint hulls
\begin{align}
    \mathcal H_{\mathrm{all}}(\theta)
    &=
    \operatorname{conv}
    \{N_{p,c}(\theta):
      p\in\mathcal P,\ c\in\mathcal C_p\},
    \label{eq:e2e_pooled_hull}\\
    \mathcal H_p(\theta)
    &=
    \operatorname{conv}
    \{N_{p,c}(\theta):c\in\mathcal C_p\}.
    \label{eq:e2e_target_hull}
\end{align}

\begin{theorem}[End-to-end shared and target-aware margin envelopes]
\label{thm:e2e_margin_envelopes}
For every fixed $\theta$,
\begin{align}
    \gamma_{\mathrm{sh}}(\theta)
    &=
    \operatorname{dist}_F
    \bigl(0,\mathcal H_{\mathrm{all}}(\theta)\bigr),
    \label{eq:e2e_fixed_shared_hull}\\
    \gamma_{\mathrm{ta}}(\theta)
    &=
    \min_{p\in\mathcal P}
    \operatorname{dist}_F
    \bigl(0,\mathcal H_p(\theta)\bigr),
    \label{eq:e2e_fixed_target_hull}
\end{align}
and consequently
\begin{equation}
    \gamma_{\mathrm{sh}}(\theta)
    \le
    \gamma_{\mathrm{ta}}(\theta).
    \label{eq:e2e_fixed_dominance}
\end{equation}

Let $\Theta$ be the admissible class of end-to-end representation
parameters and define
\begin{equation}
    \Gamma_{\mathrm{sh}}
    =
    \sup_{\theta\in\Theta}
    \gamma_{\mathrm{sh}}(\theta),
    \qquad
    \Gamma_{\mathrm{ta}}
    =
    \sup_{\theta\in\Theta}
    \gamma_{\mathrm{ta}}(\theta).
    \label{eq:e2e_margin_envelopes}
\end{equation}
Then
\begin{equation}
    \Gamma_{\mathrm{sh}}
    \le
    \Gamma_{\mathrm{ta}}.
    \label{eq:e2e_margin_dominance}
\end{equation}
Moreover, suppose
\begin{equation}
    0\in\mathcal H_{\mathrm{all}}(\theta)
    \qquad
    \text{for every }\theta\in\Theta,
    \label{eq:e2e_uniform_conflict}
\end{equation}
while there exists $\theta_0\in\Theta$ such that
\begin{equation}
    0\notin\mathcal H_p(\theta_0)
    \qquad
    \text{for every }p\in\mathcal P .
    \label{eq:e2e_targetwise_feasibility}
\end{equation}
Then
\begin{equation}
    \Gamma_{\mathrm{sh}}=0,
    \qquad
    \Gamma_{\mathrm{ta}}>0 .
    \label{eq:e2e_strict_separation}
\end{equation}
\end{theorem}

\begin{proof}
For fixed $\theta$, index the pooled constraints by
$k=1,\ldots,K$. Since the minimum of finitely many scalars equals the
minimum over their convex combinations,
\begin{equation}
    \min_k\langle G,N_k(\theta)\rangle_F
    =
    \min_{\lambda\in\Delta_K}
    \left\langle
      G,\sum_{k=1}^K\lambda_kN_k(\theta)
    \right\rangle_F .
\end{equation}
The Frobenius unit ball and simplex are compact and convex, and the
objective is bilinear. The minimax theorem therefore yields
\begin{align}
    \gamma_{\mathrm{sh}}(\theta)
    &=
    \min_{\lambda\in\Delta_K}
    \max_{G\in\mathbb B_F}
    \left\langle
      G,\sum_{k=1}^K\lambda_kN_k(\theta)
    \right\rangle_F \\
    &=
    \min_{\lambda\in\Delta_K}
    \left\|
      \sum_{k=1}^K\lambda_kN_k(\theta)
    \right\|_F,
\end{align}
which proves Eq.~\eqref{eq:e2e_fixed_shared_hull}.

Applying the same argument separately to each target gives
\begin{equation}
    \max_{G_p\in\mathbb B_F}
    \min_{c\in\mathcal C_p}
    \langle G_p,N_{p,c}(\theta)\rangle_F
    =
    \operatorname{dist}_F
    \bigl(0,\mathcal H_p(\theta)\bigr).
\end{equation}
Choosing an optimizer independently for every target proves
Eq.~\eqref{eq:e2e_fixed_target_hull}. Since
$\mathcal H_p(\theta)\subseteq
\mathcal H_{\mathrm{all}}(\theta)$,
Eq.~\eqref{eq:e2e_fixed_dominance} follows.

Taking the supremum over $\theta$ proves
Eq.~\eqref{eq:e2e_margin_dominance}. Under
Eq.~\eqref{eq:e2e_uniform_conflict}, every pooled hull contains the
origin, so $\Gamma_{\mathrm{sh}}=0$. Under
Eq.~\eqref{eq:e2e_targetwise_feasibility}, each
$\mathcal H_p(\theta_0)$ is compact and excludes the origin. Since
$\mathcal P$ is finite,
\begin{equation}
    \Gamma_{\mathrm{ta}}
    \ge
    \min_{p\in\mathcal P}
    \operatorname{dist}_F
    \bigl(0,\mathcal H_p(\theta_0)\bigr)
    >0.
\end{equation}
\end{proof}

Theorem~\ref{thm:e2e_margin_envelopes} does not assume that the encoder
remains fixed. Instead, it asks whether the admissible representation
class contains a realization that removes the pooled conflict. An
arbitrarily expressive representation may, in principle, reshape the
constraints into a compatible pooled configuration. Conversely, if the
pooled conflict persists throughout the admissible representation
class while the target-wise systems remain feasible, target-aware
scoring retains a strict end-to-end margin advantage.

\subsection{Relation to the DrugLens Parameterization}
\label{app:e2e_druglens_class}

The preceding target-aware envelope allows arbitrary symmetric
operators. The following statement instead concerns the actual
rank-one DrugLens hypothesis class.

\begin{proposition}[Hypothesis-class containment]
\label{prop:e2e_hypothesis_containment}
Let $\mathcal F_{\mathrm{id}}$ be the end-to-end score class with
$A_p=I$ for every target. Let $\mathcal F_{\mathrm{DL}}$ be the score
class with
\begin{equation}
    A_p
    =
    I+(\rho_p-1)q_pq_p^*,
    \qquad
    \rho_p=\exp\!\bigl(a_{\max}\tanh b_p\bigr),
    \qquad
    \|q_p\|_2=1,
    \label{eq:e2e_druglens_class}
\end{equation}
where the representation parameters are jointly optimized in both
classes. Then
\begin{equation}
    \mathcal F_{\mathrm{id}}
    \subseteq
    \mathcal F_{\mathrm{DL}}.
    \label{eq:e2e_identity_containment}
\end{equation}
Consequently, for any empirical objective $\mathcal L$,
\begin{equation}
    \inf_{f\in\mathcal F_{\mathrm{DL}}}\mathcal L(f)
    \le
    \inf_{f\in\mathcal F_{\mathrm{id}}}\mathcal L(f).
    \label{eq:e2e_objective_containment}
\end{equation}
\end{proposition}

\begin{proof}
Setting $b_p=0$ gives $\rho_p=1$ and hence $A_p=I$, independently of
$q_p$. Therefore every identity-metric score realized by
$\mathcal F_{\mathrm{id}}$ is also realized by
$\mathcal F_{\mathrm{DL}}$ using the same representation parameters.
The objective inequality follows from containment of the feasible
classes.
\end{proof}

Proposition~\ref{prop:e2e_hypothesis_containment} is an expressivity
statement, not an optimization or generalization guarantee. It shows
that the target-aware parameterization retains the shared solution,
while Theorem~\ref{thm:e2e_margin_envelopes} characterizes when a
broader oracle target-aware family can possess a strictly larger
end-to-end margin envelope.

\subsection{Implications}
\label{app:e2e_implications}

The analysis yields three conclusions. First, metric and representation
effects are not uniquely identifiable from end-to-end ranking scores.
Second, this target-wise equivalence does not imply that one shared
representation transformation can absorb a heterogeneous collection of
target metrics. Third, the convex-hull limitation extends to
end-to-end training by optimizing the corresponding hull distances over
the admissible representation class.

Accordingly, the theory does not assign a causal fraction of the
performance gain to either the representation or the metric. Rather,
DrugLens exposes a bounded, low-rank, target-conditioned local
deformation as an explicit architectural degree of freedom. The
frozen-backbone few-shot setting is the special case in which the
representation is fixed by construction and adaptation is restricted
to this explicit metric degree of freedom.

\FloatBarrier
\section{Robustness and Efficiency Analyses}
\label{app:robustness_efficiency}

This section provides additional analyses of the metric-specific
hyperparameters, parameter overhead, and numerical stability of
DrugLens. The sensitivity experiments use a fixed random seed and the
same data split and optimization protocol as the main experiments.
They are intended to assess controlled robustness rather than to
reselect the reported default configuration.

\subsection{Hyperparameter Sensitivity}
\label{app:metric_sensitivity}

We examine two metric-specific hyperparameters:
the maximum log-metric strength $a_{\max}$ in
Eq.~\eqref{eq:app_bounded_eigenvalues}, and the overall metric-regularization
coefficient $\lambda_{\mathrm{metric}}$ in
Eq.~\eqref{eq:app_complete_objective}.
For each experiment, only the evaluated hyperparameter is changed,
while all remaining model, data, and optimization settings are held
fixed. All
new variants are trained using the same seed and protocol.

\begin{table}[htbp]
\centering
\caption{Controlled single-seed sensitivity analysis on JACS and
MERCK. The reported metric is Pearson's $r$ or Spearman's $\rho$.
The default configuration is highlighted in bold.}
\label{tab:metric_hyperparameter_sensitivity}
\small
\setlength{\tabcolsep}{3.2pt}
\begin{tabular}{lccccc}
\toprule
Parameter & Value
& \multicolumn{2}{c}{JACS}
& \multicolumn{2}{c}{MERCK} \\
\cmidrule(lr){3-4}
\cmidrule(lr){5-6}
& & $r$ & $\rho$ & $r$ & $\rho$ \\
\midrule
\multirow{3}{*}{$a_{\max}$}
& $0.5$ & 0.6773 & 0.6694 & 0.5778 & 0.5296 \\
& $\mathbf{1.0}$ & \textbf{0.7362} & \textbf{0.7194}
                    & \textbf{0.6191} & \textbf{0.5961} \\
& $2.0$ & 0.7144 & 0.6992 & 0.5904 & 0.5569 \\
\midrule
\multirow{3}{*}{$\lambda_{\mathrm{metric}}$}
& $0.1$ & 0.6915 & 0.6994 & 0.5011 & 0.4657 \\
& $\mathbf{1.0}$ & \textbf{0.7362} & \textbf{0.7194}
                    & \textbf{0.6191} & \textbf{0.5961} \\
& $10.0$ & 0.6138 & 0.6158 & 0.5606 & 0.5020 \\
\bottomrule
\end{tabular}
\end{table}

As shown in Table~\ref{tab:metric_hyperparameter_sensitivity},
the default $a_{\max}=1$ performs best on both benchmarks. A smaller
value limits the admissible metric deformation, while increasing the
range to $a_{\max}=2$ does not provide additional gains. Similarly,
both weaker and stronger metric regularization reduce the overall
ranking performance. The default
$\lambda_{\mathrm{metric}}=1$ therefore provides the strongest
cross-benchmark balance among the tested settings.

These results constitute a controlled single-seed sensitivity study
and are not used for test-set model selection. In particular, the
reported default configuration remains unchanged.

\subsection{Parameter Overhead}
\label{app:parameter_overhead}

We distinguish the shared metric-head network used during pretraining
from the explicit pocket-specific metric optimized during few-shot
adaptation. The complete DrugLens model contains approximately
$130.00$M parameters. The two-layer metric-head MLP contributes only
$0.396$M parameters, corresponding to approximately $0.305\%$ of the
complete model.

During few-shot metric adaptation, all shared model components,
including the metric-head MLP, are frozen. Only the explicit
pocket-specific direction matrix and strength vector are optimized.
For a rank-$K$ adapter with representation dimension $n$, the number
of trainable parameters is
\begin{equation}
    P_{\mathrm{adapter}}(K)
    =
    nK + K
    =
    K(n+1).
    \label{eq:adapter_parameter_count}
\end{equation}
For the reported setting $n=128$ and $K=4$, this gives
$4(128+1)=516$ trainable parameters.

\begin{table}[htbp]
\centering
\caption{Parameter overhead of the DrugLens metric modules.
The 516-parameter few-shot adapter is distinct from the shared
metric-head MLP used during pretraining.}
\label{tab:metric_parameter_overhead}
\small
\setlength{\tabcolsep}{5pt}
\begin{tabular}{lrr}
\toprule
Component & Parameters & Fraction of full model \\
\midrule
Complete DrugLens model
& 130,003,634 & 100\% \\
Pretrained metric-head MLP
& 395,905 & 0.3045\% \\
Rank-four few-shot adapter
& 516 & 0.0004\% \\
\bottomrule
\end{tabular}
\end{table}

Table~\ref{tab:metric_parameter_overhead} shows that the
target-conditioned metric introduces a small parameter overhead during
pretraining, while adaptation to a new target updates only a negligible
fraction of the complete model. The frequently reported 516-parameter
count refers exclusively to the explicit rank-four few-shot adapter,
not to the shared metric-head MLP.

\subsection{Numerical Stability}
\label{app:numerical_stability}

We evaluate the numerical consistency of the Lorentz metric
construction using 10,000 synthetic target--ligand pairs distributed
across eight targets. The tests cover both FP32 and FP16 execution and
measure the hyperboloid residual, tangent-space validity, direction
normalization, positivity of the metric distance, and exact recovery
of the identity metric.

For a hyperbolic point $h$ and a metric direction $q$, we report
\begin{align}
    \epsilon_{\mathrm{man}}
    &=
    \left|
    \langle h,h\rangle_L+\frac{1}{\kappa}
    \right|,
    \\
    \epsilon_{\mathrm{tan}}
    &=
    \left|
    \langle h^{\mathrm{poc}},q\rangle_L
    \right|,
    \\
    \epsilon_{\mathrm{norm}}
    &=
    \left|
    \langle q,q\rangle_L-1
    \right|.
\end{align}
Identity recovery is evaluated by setting the metric strength to
$\rho=1$ and comparing the resulting score with the standard identity
metric.

\begin{table}[htbp]
\centering
\caption{Synthetic numerical-stability checks over 10,000
target--ligand pairs from eight targets. Residual entries report the
maximum observed value.}
\label{tab:metric_numerical_stability}
\small
\setlength{\tabcolsep}{5pt}
\begin{tabular}{lcc}
\toprule
Check & FP32 & FP16 \\
\midrule
Manifold residual
$\epsilon_{\mathrm{man}}$
& $2.4{\times}10^{-7}$
& $1.95{\times}10^{-3}$ \\
Tangency residual
$\epsilon_{\mathrm{tan}}$
& $1.0{\times}10^{-8}$
& $6.10{\times}10^{-5}$ \\
Direction-norm residual
$\epsilon_{\mathrm{norm}}$
& $1.2{\times}10^{-7}$
& $9.77{\times}10^{-4}$ \\
Minimum $D_A^2(v)$
& 0.34059
& 0.34009 \\
NaN/Inf count
& 0
& 0 \\
Invalid negative-distance count
& 0
& 0 \\
Identity-recovery max error
& 0
& 0 \\
Identity-recovery Spearman $\rho$
& 1.000
& 1.000 \\
Top-10 / top-100 overlap
& 1.000 / 1.000
& 1.000 / 1.000 \\
\bottomrule
\end{tabular}
\end{table}

As summarized in Table~\ref{tab:metric_numerical_stability}, no
non-finite values or invalid negative squared distances are observed
in either precision. Identity-metric recovery is exact, preserving
both the scores and the complete ligand ordering. FP16 increases the
geometric residuals to approximately the $10^{-3}$ scale, but this
does not alter the resulting ranking in the tested cases. These tests
isolate the numerical behavior of the metric construction and scoring
operations rather than constituting a full end-to-end checkpoint
audit.

\FloatBarrier
\section{Additional Few-Shot Adaptation Analyses}
\label{app:fewshot_additional}

This section provides additional analyses of the few-shot adaptation
experiment in Section~5.4. We focus on the questions directly related
to the reported DrugLens adapter: whether the rank expansion preserves
the pretrained score, how much local metric capacity is useful, and
how metric-only adaptation compares with full-model tuning as the
number of affinity measurements increases.

All experiments use the EV-A71 2A benchmark, the same fixed pool of
25 adaptation compounds, and the same 469-compound test set as in the
main experiment. For every tuning size, results are evaluated over the
same 100 adaptation subsets. Unless otherwise stated, all shared model
components are frozen and only the explicit pocket-specific metric
parameters are optimized. We report the final adaptation step and do
not use test-set performance for checkpoint selection.

\subsection{Protocol and Initialization Consistency}
\label{app:fewshot_initialization_consistency}

For a rank-$K$ adapter, the first metric component is initialized from
the pretrained rank-one DrugLens metric, while each newly introduced
component is assigned unit strength, $\rho_{t,r}=1$. Consequently, all
additional components initially contribute zero to the adapted score.

We verify this property for
\[
    K\in\{1,2,3,4,8,16,32\}.
\]
For every tested rank, the step-zero predictions recover the pretrained
rank-one scores up to FP32 numerical precision. The corresponding
Spearman correlation is $1.0$, with zero pairwise-order disagreement.
Thus, the rank comparisons below differ only in their adaptation
capacity and not in their initial ligand ordering.

For representation dimension $n=128$, the explicit rank-$K$ adapter
contains
\begin{equation}
    P_{\mathrm{adapter}}(K)
    =
    nK+K
    =
    K(n+1)
    \label{eq:fewshot_rank_parameter_count}
\end{equation}
trainable parameters. In particular, the rank-four adapter used in the
main experiment contains $4(128+1)=516$ trainable parameters.

\subsection{Small-Rank Metric Expansion}
\label{app:fewshot_rank_ablation}

\begin{figure}[htbp]
    \centering
    \includegraphics[width=\linewidth]
    {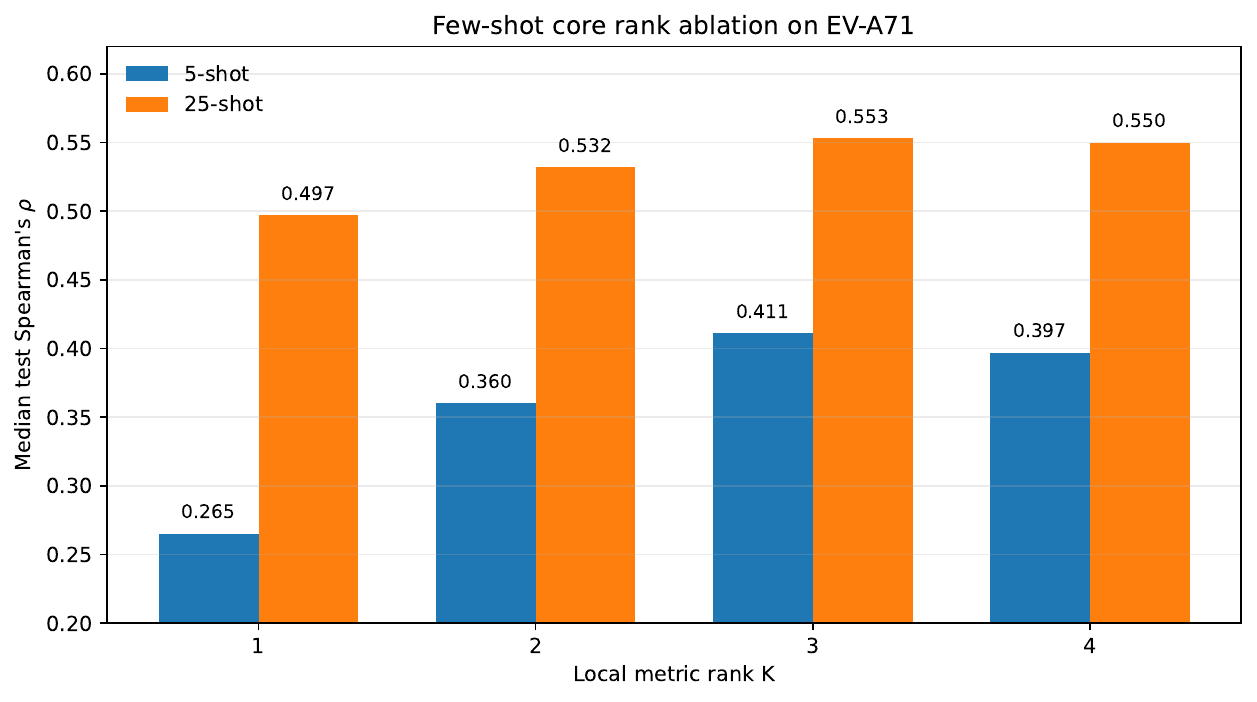}
    \caption{Few-shot adaptation with different local metric ranks on
    EV-A71. Each curve reports the median test-set Spearman correlation
    over the same 100 adaptation subsets. All shared representations
    are frozen, and only the explicit rank-$K$ metric is optimized.}
    \label{fig:fewshot_core_rank_ablation}
\end{figure}

We first vary the local metric rank over
$K\in\{1,2,3,4\}$ while retaining the same optimization protocol for
all ranks. Figure~\ref{fig:fewshot_core_rank_ablation} reports the
median test-set Spearman correlation over 100 matched adaptation
subsets for each tuning size.

\begin{table}[htbp]
\centering
\caption{Effect of the few-shot metric rank on EV-A71. Results are
median test-set Spearman correlations over 100 adaptation subsets.}
\label{tab:fewshot_rank_ablation}
\small
\setlength{\tabcolsep}{5pt}
\begin{tabular}{rccc}
\toprule
Rank $K$ & Parameters & 5-shot $\rho$ & 25-shot $\rho$ \\
\midrule
1 & 129 & 0.265 & 0.497 \\
2 & 258 & 0.360 & 0.532 \\
3 & 387 & \textbf{0.411} & \textbf{0.553} \\
4 & 516 & 0.397 & 0.550 \\
\bottomrule
\end{tabular}
\end{table}

As summarized in Table~\ref{tab:fewshot_rank_ablation}, expanding the
local metric beyond rank one substantially improves few-shot
adaptation. At five shots, the median Spearman correlation increases
from $0.265$ for $K=1$ to $0.411$ and $0.397$ for $K=3$ and $K=4$,
respectively. A similar pattern is observed at 25 shots.

The results indicate that the useful gain is obtained by moving from a
single target-specific direction to a small number of directions.
Ranks three and four perform similarly and form a stable small-rank
regime. Accordingly, the rank-four setting used in the main experiment
should be interpreted as a fixed lightweight design within this regime,
rather than as a claim that four is the uniquely optimal rank.

\subsection{Effective Metric Capacity}
\label{app:fewshot_effective_capacity}

We further test larger adapters with
$K\in\{8,16,32\}$. Table~\ref{tab:fewshot_large_rank} reports their
25-shot performance together with the corresponding effective metric
rank. The effective rank is computed from the normalized absolute
per-component score contributions. Let
\begin{equation}
    c_{j,r}
    =
    (\rho_{t,r}-1)
    \left\langle v_{t,j},q_{t,r}\right\rangle_L^2
\end{equation}
be the contribution of component $r$ to ligand $j$, and define
\begin{equation}
    w_r
    =
    \frac{1}{|\mathcal M_t|}
    \sum_{j\in\mathcal M_t}|c_{j,r}|,
    \qquad
    p_r
    =
    \frac{w_r}{\sum_s w_s}.
\end{equation}
We measure the effective rank as
\begin{equation}
    K_{\mathrm{eff}}
    =
    \exp\left(
        -\sum_{r=1}^{K}p_r\log(p_r+\epsilon)
    \right).
    \label{eq:fewshot_effective_rank}
\end{equation}

\begin{table}[htbp]
\centering
\caption{Nominal and effective metric capacity at 25 shots. Results are
medians over 100 adaptation subsets.}
\label{tab:fewshot_large_rank}
\small
\setlength{\tabcolsep}{5pt}
\begin{tabular}{rccc}
\toprule
Rank $K$ & Parameters & Spearman $\rho$ & Effective rank \\
\midrule
4  & 516   & 0.550 & 2.36 \\
8  & 1,032 & \textbf{0.552} & 2.83 \\
16 & 2,064 & 0.543 & 3.57 \\
32 & 4,128 & 0.536 & 4.23 \\
\bottomrule
\end{tabular}
\end{table}

Increasing the nominal rank beyond eight provides no measurable
performance improvement under the current protocol. In particular,
$K=4$ and $K=8$ achieve nearly identical results, whereas $K=16$ and
$K=32$ are slightly lower.

Moreover, nominal rank grows much faster than effective rank. Increasing
$K$ from $4$ to $32$ multiplies the number of available directions by
eight, but the median effective rank increases only from $2.36$ to
$4.23$. This result indicates that the additional high-rank directions
are only weakly utilized under the available target-specific
supervision and is consistent with the observed performance saturation.

We additionally tested both the original summed initialization
regularizer and a rank-normalized variant. Rank normalization does not
recover the performance of $K=16$ or $K=32$, suggesting that the
large-rank saturation is not explained solely by the scaling of the
initialization penalty.

\subsection{Metric-Only versus Full-Model Adaptation}
\label{app:fewshot_metric_vs_full}

We next compare DrugLens metric-only adaptation with DrugLens
full-model tuning. The comparison is paired by the exact compound sets
used for adaptation; all 100 subsets are successfully matched for each
of the eight tuning sizes.


The comparison reveals a clear data-dependent transition. At five
shots, metric-only adaptation has a median paired advantage of
\begin{equation}
    \operatorname{median}
    \left(
        \rho_{\mathrm{metric}}
        -
        \rho_{\mathrm{full}}
    \right)
    =
    0.017.
\end{equation}
Full-model tuning catches up at approximately $8$--$10$ observations
and becomes stronger in the larger-data regime. At 25 shots, the
corresponding paired difference is
\begin{equation}
    \operatorname{median}
    \left(
        \rho_{\mathrm{metric}}
        -
        \rho_{\mathrm{full}}
    \right)
    =
    -0.082.
\end{equation}

These results support the interpretation in the main text: metric-only
adaptation provides an effective and highly parameter-efficient
strategy when only a few affinity measurements are available, while
full-model tuning can achieve a higher ceiling once sufficient
target-specific supervision is provided. Metric adaptation should
therefore be viewed as a low-data adaptation mechanism rather than as
a universal replacement for full-model tuning.

\paragraph{Robustness and scope.}
The metric-only results are stable over
$\lambda_{\mathrm{init}}\in
\{0,10^{-4},10^{-3},10^{-2}\}$, with the reported
$\lambda_{\mathrm{init}}=10^{-3}$ lying in the resulting stable
region. All conclusions in this section are restricted to the EV-A71
benchmark and the evaluated adaptation protocol; they do not imply a
universally optimal metric rank or guarantee the same transition point
for other unseen targets.

\begin{table}[htbp]
\centering
\caption{Composition of the JACS benchmark used for latency evaluation.
The ligand and perturbation counts follow the original FEP+ benchmark.}
\label{tab:jacs_latency_composition}
\vspace{1mm}
\small
\setlength{\tabcolsep}{7pt}
\begin{tabular}{lrr}
\toprule
Target & No. ligands & No. FEP edges \\
\midrule
BACE1    & 36 & 58 \\
CDK2     & 16 & 25 \\
JNK1     & 21 & 31 \\
MCL1     & 42 & 71 \\
P38      & 34 & 56 \\
PTP1B    & 23 & 49 \\
Thrombin & 11 & 16 \\
TYK2     & 16 & 24 \\
\midrule
\textbf{Total} & \textbf{199} & \textbf{330} \\
\bottomrule
\end{tabular}
\end{table}

\FloatBarrier
\section{Proof of Theorem 3.2}
\label{app:proof_shared_margin}

We provide the proof of Theorem~3.2. Recall that
$\mathbb{S}(\mathbb{R}^{d})$ is equipped with the Frobenius
inner product
\begin{equation}
    \langle A,B\rangle_F
    :=
    \operatorname{tr}(A^\top B).
\end{equation}
Since all constraint matrices and scoring operators are symmetric,
$\operatorname{tr}(GN_k)=\langle G,N_k\rangle_F$.

\begin{proof}[Proof of Theorem~3.2]
Let
\begin{equation}
    \mathcal{C}
    :=
    \operatorname{conv}\{N_1,\ldots,N_K\}
    \subseteq
    \mathbb{S}(\mathbb{R}^{d})
\end{equation}
denote the convex hull of the pooled constraint matrices. For every
$G\in\mathbb{S}(\mathbb{R}^{d})$, linearity of the Frobenius inner
product gives
\begin{equation}
    \min_{1\leq k\leq K}
    \langle G,N_k\rangle_F
    =
    \min_{N\in\mathcal{C}}
    \langle G,N\rangle_F.
    \label{eq:min_over_constraint_hull}
\end{equation}
Indeed, every $N\in\mathcal{C}$ can be written as
$N=\sum_{k=1}^{K}\lambda_kN_k$ for some
$\lambda\in\Delta_K$, and therefore
\begin{equation}
    \left\langle
        G,\sum_{k=1}^{K}\lambda_kN_k
    \right\rangle_F
    =
    \sum_{k=1}^{K}
    \lambda_k\langle G,N_k\rangle_F
    \geq
    \min_k\langle G,N_k\rangle_F.
\end{equation}
The reverse inequality follows because every $N_k$ belongs to
$\mathcal{C}$.

Because $\mathcal{C}$ is nonempty, compact, and convex, there exists
a nearest point to the origin,
\begin{equation}
    N^\star
    \in
    \arg\min_{N\in\mathcal{C}}\|N\|_F.
\end{equation}
Thus,
\begin{equation}
    \|N^\star\|_F
    =
    \operatorname{dist}_F(0,\mathcal{C}).
    \label{eq:closest_constraint_hull_point}
\end{equation}

We first establish an upper bound. For any symmetric $G$ satisfying
$\|G\|_F\leq1$,
\begin{align}
    \min_{N\in\mathcal{C}}
    \langle G,N\rangle_F
    &\leq
    \langle G,N^\star\rangle_F
    \\
    &\leq
    \|G\|_F\|N^\star\|_F
    \\
    &\leq
    \|N^\star\|_F,
\end{align}
where the second inequality is the Cauchy--Schwarz inequality.
Taking the maximum over all feasible $G$ yields
\begin{equation}
    \gamma^\star
    \leq
    \|N^\star\|_F.
    \label{eq:shared_margin_upper_bound}
\end{equation}

It remains to prove the matching lower bound. We distinguish two
cases.

If $N^\star=0$, then Eq.~\eqref{eq:shared_margin_upper_bound} gives
$\gamma^\star\leq0$. On the other hand, the feasible choice $G=0$
gives
\begin{equation}
    \min_{N\in\mathcal{C}}
    \langle G,N\rangle_F
    =0,
\end{equation}
and hence $\gamma^\star\geq0$. Therefore
\begin{equation}
    \gamma^\star=0=\|N^\star\|_F.
\end{equation}

Suppose now that $N^\star\neq0$. Since $N^\star$ is the Euclidean
projection of the origin onto the closed convex set $\mathcal{C}$, it
satisfies the projection inequality
\begin{equation}
    \langle N-N^\star,N^\star\rangle_F
    \geq0
    \qquad
    \text{for every }N\in\mathcal{C}.
    \label{eq:projection_inequality}
\end{equation}
For completeness, consider any $N\in\mathcal{C}$ and the segment
\begin{equation}
    N(t)
    =
    (1-t)N^\star+tN,
    \qquad t\in[0,1].
\end{equation}
Convexity gives $N(t)\in\mathcal{C}$. Since $N^\star$ minimizes the
squared Frobenius norm over $\mathcal{C}$, the right derivative at
$t=0$ must be nonnegative:
\begin{align}
    0
    &\leq
    \left.
    \frac{d}{dt}
    \|N(t)\|_F^2
    \right|_{t=0^+}
    \\
    &=
    2\langle N^\star,N-N^\star\rangle_F,
\end{align}
which proves Eq.~\eqref{eq:projection_inequality}.

Define
\begin{equation}
    G^\star
    :=
    \frac{N^\star}{\|N^\star\|_F}.
\end{equation}
Then $G^\star$ is symmetric and satisfies $\|G^\star\|_F=1$. For
every $N\in\mathcal{C}$,
\begin{align}
    \langle G^\star,N\rangle_F
    &=
    \frac{
        \langle N^\star,N^\star\rangle_F
        +
        \langle N^\star,N-N^\star\rangle_F
    }{
        \|N^\star\|_F
    }
    \\
    &\geq
    \|N^\star\|_F,
\end{align}
where the inequality follows from
Eq.~\eqref{eq:projection_inequality}. Equality holds at
$N=N^\star$, and hence
\begin{equation}
    \min_{N\in\mathcal{C}}
    \langle G^\star,N\rangle_F
    =
    \|N^\star\|_F.
\end{equation}
Therefore,
\begin{equation}
    \gamma^\star
    \geq
    \|N^\star\|_F.
    \label{eq:shared_margin_lower_bound}
\end{equation}

Combining
Eqs.~\eqref{eq:shared_margin_upper_bound}
and~\eqref{eq:shared_margin_lower_bound} gives
\begin{equation}
    \gamma^\star
    =
    \|N^\star\|_F
    =
    \operatorname{dist}_F
    \left(
        0,
        \operatorname{conv}\{N_1,\ldots,N_K\}
    \right).
\end{equation}

Finally, every element of $\mathcal{C}$ is a convex combination of
the constraint matrices. Therefore,
\begin{align}
    \operatorname{dist}_F(0,\mathcal{C})
    &=
    \min_{\lambda\in\Delta_K}
    \left\|
        \sum_{k=1}^{K}\lambda_kN_k
    \right\|_F,
\end{align}
which proves the claimed simplex representation.

Since $\mathcal{C}$ is compact,
\begin{equation}
    \operatorname{dist}_F(0,\mathcal{C})>0
    \quad\Longleftrightarrow\quad
    0\notin\mathcal{C}.
\end{equation}
Hence a strictly positive shared symmetric margin exists if and only
if the origin is outside the constraint hull. If
$N_{k'}=-N_k$ for some pair of constraints, then
\begin{equation}
    0
    =
    \frac{1}{2}N_k+\frac{1}{2}N_{k'}
    \in\mathcal{C},
\end{equation}
so $\gamma^\star=0$.

Finally, every SPD scoring operator satisfying
$\|G\|_F\leq1$ is also feasible in the symmetric optimization defining
$\gamma^\star$. Therefore, the supremum of the worst-case margin over
shared SPD metrics is upper bounded by $\gamma^\star$.
\end{proof}

\FloatBarrier
\section{Details of Affinity-Ranking Benchmarks}
\label{app:affinity_ranking_benchmarks}

\subsection{Data Deduplication}
\label{app:benchmark_deduplication}

To prevent data leakage between model training and evaluation, we
performed strict protein-sequence-level deduplication against all
targets in the JACS, MERCK, and Hermite benchmarks. Specifically,
before training, we collected the protein sequences of all evaluation
targets and removed from the training corpus every record associated
with a duplicated benchmark-target sequence. Consequently, none of
the evaluation targets from these three benchmarks was present in the
training data. This filtering procedure
was applied before model optimization and was kept fixed across all
reported experiments.

\subsection{Benchmark Composition}
\label{app:benchmark_composition}

We evaluate affinity-ranking performance on three complementary
benchmarks: JACS, MERCK, and Hermite. JACS contains 8 protein targets
and 199 ligands, MERCK contains 8 protein targets and 262 ligands, and
Hermite contains 14 protein targets and 107 ligands. The detailed
target-wise composition of the three benchmarks is reported in
Tables~\ref{tab:jacs_benchmark_details},
\ref{tab:merck_benchmark_details}, and
\ref{tab:hermite_benchmark_details}. Target names follow the
nomenclature used by the corresponding benchmarks.

\begin{table}[htbp]
\centering
\caption{Target-wise composition of the JACS affinity-ranking
benchmark. JACS contains 8 protein targets and 199 ligands in total.}
\label{tab:jacs_benchmark_details}
\small
\setlength{\tabcolsep}{10pt}
\begin{tabular}{lc}
\toprule
Target & No. of ligands \\
\midrule
BACE     & 36 \\
CDK2     & 16 \\
JNK1     & 21 \\
MCL1     & 42 \\
P38      & 34 \\
PTP1B    & 23 \\
Thrombin & 11 \\
TYK2     & 16 \\
\midrule
\textbf{Total} & \textbf{199} \\
\bottomrule
\end{tabular}
\end{table}

\begin{table}[htbp]
\centering
\caption{Target-wise composition of the MERCK affinity-ranking
benchmark. MERCK contains 8 protein targets and 262 ligands in total.}
\label{tab:merck_benchmark_details}
\small
\setlength{\tabcolsep}{10pt}
\begin{tabular}{lc}
\toprule
Target & No. of ligands \\
\midrule
CDK8   & 32 \\
cMet   & 24 \\
EG5    & 28 \\
HIF2A  & 41 \\
PFKFB3 & 40 \\
SHP2   & 26 \\
SYK    & 44 \\
TNKS2  & 27 \\
\midrule
\textbf{Total} & \textbf{262} \\
\bottomrule
\end{tabular}
\end{table}

\begin{table}[htbp]
\centering
\caption{Target-wise composition of the Hermite affinity-ranking
benchmark. Hermite contains 14 protein targets and 107 ligands in
total.}
\label{tab:hermite_benchmark_details}
\small
\setlength{\tabcolsep}{10pt}
\begin{tabular}{lc}
\toprule
Target & No. of ligands \\
\midrule
3CLPro     & 5  \\
ACK1       & 6  \\
BCL6       & 6  \\
CDK4       & 6  \\
Eg5        & 7  \\
FKBP12     & 6  \\
FXR        & 6  \\
Galectin-3 & 8  \\
HNE        & 6  \\
HSP90      & 11 \\
KRAS-G12D  & 10 \\
PAK4       & 10 \\
Pka        & 8  \\
mGluR5     & 12 \\
\midrule
\textbf{Total} & \textbf{107} \\
\bottomrule
\end{tabular}
\end{table}

\FloatBarrier
\section{Details of the MoleculeACE--Ki CliffPair and OpenBind Benchmarks}
\label{app:activity_cliff_openbind_details}

\subsection{Construction of the MoleculeACE--Ki CliffPair Benchmark}
\label{app:moleculeace_cliffpair_construction}

We constructed the MoleculeACE--Ki CliffPair benchmark from the
compound-level activity data provided by MoleculeACE
~\cite{vantilborgExposingLimitationsMolecular2022}. The objective is to evaluate local
affinity discrimination between structurally similar compounds rather
than absolute score calibration across heterogeneous assays. Therefore,
all molecular pairs are constructed within the same CHEMBL target and
the same assay endpoint.

For each target--endpoint assay, a molecular pair $(A,B)$ is retained
only when it satisfies all of the following criteria:
\begin{enumerate}
    \item both compounds belong to the same CHEMBL target and assay
    endpoint;
    \item their reported molecular similarity satisfies
    \begin{equation}
        \mathrm{Similarity}(A,B) \geq 0.9;
    \end{equation}
    \item their absolute activity difference satisfies
    \begin{equation}
        \Delta_{\mathrm{Val}}(A,B)
        =
        \left|
        \mathrm{Val}_{A}-\mathrm{Val}_{B}
        \right|
        \geq 1.0,
    \end{equation}
    where the activity values are expressed on a logarithmic scale, so
    a difference of 1.0 approximately corresponds to a ten-fold activity
    difference;
    \item the pair does not duplicate an existing unordered molecular
    pair; and
    \item the two compounds do not have tied activity values, i.e.,
    $\mathrm{Val}_{A}\neq\mathrm{Val}_{B}$.
\end{enumerate}

The ordering of compounds $A$ and $B$ in the stored files does not
encode the affinity label. Across the complete transferred collection,
365 pairs satisfy $\mathrm{Val}_{A}>\mathrm{Val}_{B}$ and 411 satisfy
$\mathrm{Val}_{A}<\mathrm{Val}_{B}$. A pair is considered correctly
ranked when
\begin{equation}
    \operatorname{sign}\!\left(s_A-s_B\right)
    =
    \operatorname{sign}\!\left(
        \mathrm{Val}_{A}-\mathrm{Val}_{B}
    \right),
\end{equation}
where $s_A$ and $s_B$ are the model scores assigned to the two
compounds.

The original MoleculeACE split indicators for the two compounds,
\texttt{Split\_A} and \texttt{Split\_B}, are retained for provenance
and traceability. They are not used as pair-selection criteria in this
pairwise benchmark.

The initially constructed collection contains 28 target--endpoint assay
files and 776 molecular pairs. For the principal activity-cliff
evaluation, we retain only the Ki subset, which contains 21 assay files
and 661 pairs. The remaining 7 EC50 assay files, comprising 115 pairs,
are excluded. Table~\ref{tab:moleculeace_pairwise_summary} summarizes
the resulting benchmark composition.

\begin{table}[htbp]
\centering
\caption{Summary of the pairwise benchmark constructed from
MoleculeACE. The Ki-only subset is used for the principal
activity-cliff evaluation. Unique-SMILES counts are computed globally
within each subset.}
\label{tab:moleculeace_pairwise_summary}
\small
\setlength{\tabcolsep}{5pt}
\begin{tabular}{lcccc}
\toprule
Subset & Endpoint & Assays & Pairs & Unique SMILES \\
\midrule
Ki retained    & Ki    & 21 & 661 & 912  \\
EC50 excluded  & EC50  & 7  & 115 & 189  \\
\midrule
All constructed & Mixed & 28 & 776 & 1092 \\
\bottomrule
\end{tabular}
\end{table}

We use the Ki-only subset because Ki more directly reflects molecular
binding affinity and is therefore better aligned with pocket--ligand
affinity ranking. In contrast, EC50 measures assay-dependent functional
potency and can be affected by factors beyond direct binding, including
the cellular or biochemical assay system, substrate concentration,
receptor expression, molecular efficacy, signal amplification, and
cell permeability. Mixing Ki and EC50 measurements would therefore
conflate equilibrium binding-affinity discrimination with functional
assay response.

The target-wise numbers of retained Ki pairs and excluded EC50 pairs
are reported in Table~\ref{tab:moleculeace_assay_details}.

\begin{table}[htbp]
\centering
\caption{Target-wise composition of the MoleculeACE pairwise
collection. The left panel lists the Ki assays retained in the
MoleculeACE--Ki CliffPair benchmark, while the right panel lists the
EC50 assays excluded from the principal evaluation.}
\label{tab:moleculeace_assay_details}
\small
\setlength{\tabcolsep}{7pt}
\begin{tabular}{lc@{\hspace{18pt}}lc}
\toprule
\multicolumn{2}{c}{Ki retained}
&
\multicolumn{2}{c}{EC50 excluded}
\\
\cmidrule(lr){1-2}
\cmidrule(lr){3-4}
Assay & Pairs & Assay & Pairs \\
\midrule
CHEMBL1862 & 5  & CHEMBL2047 & 3  \\
CHEMBL1871 & 11 & CHEMBL218  & 14 \\
CHEMBL204  & 47 & CHEMBL235  & 22 \\
CHEMBL214  & 94 & CHEMBL237  & 16 \\
CHEMBL2147 & 3  & CHEMBL239  & 28 \\
CHEMBL219  & 52 & CHEMBL3979 & 18 \\
CHEMBL228  & 29 & CHEMBL4616 & 14 \\
CHEMBL231  & 3  &             &    \\
CHEMBL233  & 65 &             &    \\
CHEMBL234  & 64 &             &    \\
CHEMBL236  & 74 &             &    \\
CHEMBL237  & 57 &             &    \\
CHEMBL238  & 2  &             &    \\
CHEMBL244  & 40 &             &    \\
CHEMBL262  & 1  &             &    \\
CHEMBL264  & 69 &             &    \\
CHEMBL2835 & 2  &             &    \\
CHEMBL287  & 36 &             &    \\
CHEMBL2971 & 3  &             &    \\
CHEMBL4005 & 1  &             &    \\
CHEMBL4792 & 3  &             &    \\
\midrule
\textbf{Total} & \textbf{661}
&
\textbf{Total} & \textbf{115}
\\
\bottomrule
\end{tabular}
\end{table}

\subsection{OpenBind EV-A71 2A Affinity Benchmark}
\label{app:openbind_affinity_details}

We use the official OpenBind affinity-prediction benchmark for the
EV-A71 2A protease. OpenBind reports affinity measurements for 601
compounds. During dataset generation, more than 2,000 sensorgrams from
over 600 compounds, generally measured in triplicate, were manually
inspected, fitted, and analyzed by trained experimentalists. After
applying quality-control filters to these biophysical measurements,
494 compounds were retained in the official affinity benchmark
~\citep{openbind2026ev71}.

We reserve a fixed pool of 25 compounds for adaptation and use the
remaining 469 compounds exclusively for evaluation. For every tuning
size, the adaptation compounds are sampled only from the fixed
25-compound pool, while the 469-compound evaluation set remains
unchanged.

For pocket construction, we use the official protein--ligand complex
structures released with the OpenBind benchmark. For each available
complex, we extract a candidate binding pocket using a spatial cutoff
of \(6~\text{\AA}\) (six angstroms): a protein residue is included in
the pocket if at least one of its atoms lies within \(6~\text{\AA}\)
of any atom of the bound ligand. Among all candidate pockets extracted
from the official complex structures, we select the pocket containing
the largest number of protein residues and use it as the fixed pocket
input for all 494 compounds. Thus, all adaptation and evaluation
compounds are scored using the same receptor-pocket definition rather
than a compound-dependent pocket.

Table~\ref{tab:openbind_affinity_summary} summarizes the resulting
OpenBind evaluation protocol.

\begin{table}[htbp]
\centering
\caption{Summary of the OpenBind EV-A71 2A affinity benchmark and the
pocket-construction protocol used in our experiments.}
\label{tab:openbind_affinity_summary}
\small
\setlength{\tabcolsep}{8pt}
\begin{tabular}{lc}
\toprule
Item & Setting \\
\midrule
Compounds with reported affinity measurements & 601 \\
Compounds retained after quality control       & 494 \\
Fixed adaptation pool                          & 25  \\
Held-out evaluation set                        & 469 \\
Pocket extraction cutoff                       & \(6~\text{\AA}\) (six angstroms) \\
Pocket-selection criterion                     & Largest number of residues \\
\bottomrule
\end{tabular}
\end{table}

\FloatBarrier
\section{Similarity-Stratified Pairwise Analysis on MERCK}
\label{app:merck_pairwise_similarity}

Aggregate target-level correlations do not reveal whether the
improvement of DrugLens is concentrated on chemically dissimilar
ligand pairs or persists across different levels of molecular
similarity. We therefore conduct a pairwise analysis on the MERCK
benchmark by stratifying within-target ligand pairs according to
their ECFP4 Tanimoto similarity.

\begin{figure}[htbp]
    \centering
    \includegraphics[
        width=\textwidth
    ]{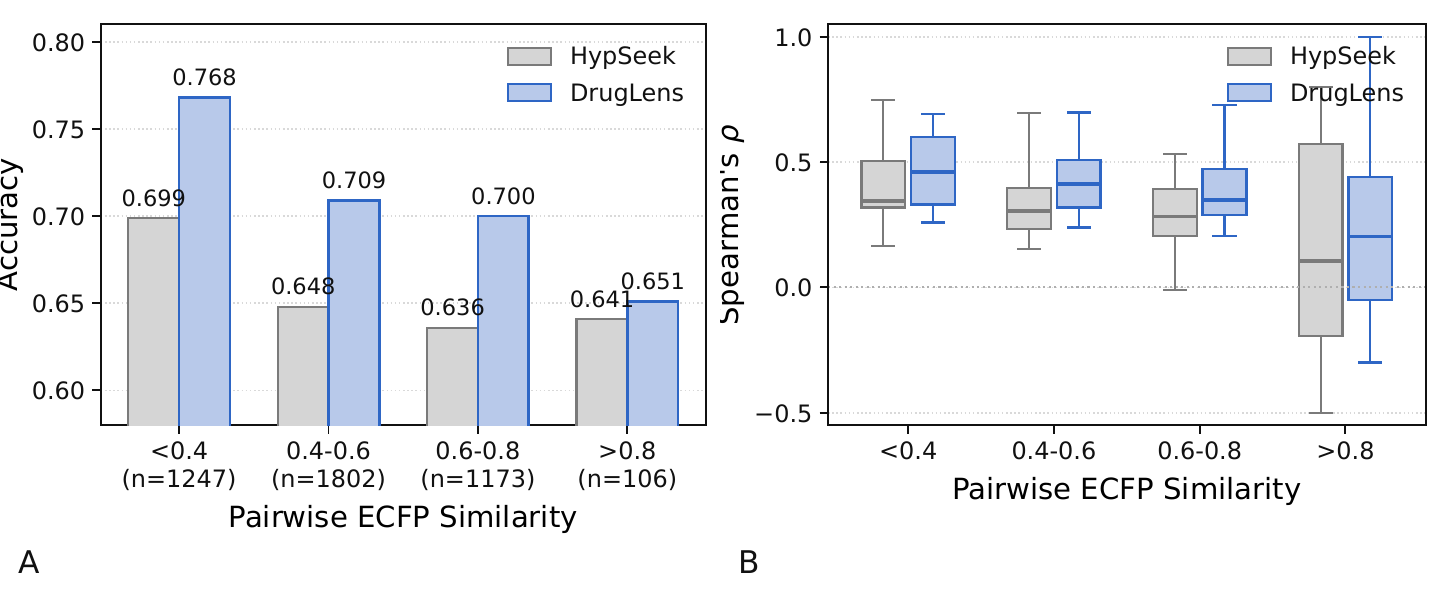}
    \caption{
        Similarity-stratified pairwise analysis on the MERCK benchmark.
        \textbf{(A)} Pairwise affinity-direction accuracy after grouping
        the 4,328 within-target ligand pairs into four ECFP4 similarity
        intervals.
        \textbf{(B)} Distribution across MERCK targets of Spearman's
        correlation between the predicted score differences and the
        experimental affinity differences within each similarity
        interval. DrugLens improves pairwise direction accuracy in all
        four intervals and generally shifts the target-wise difference
        correlations upward. The highest-similarity interval contains
        only 106 pairs and should therefore be interpreted with caution.
    }
    \label{fig:merck_pairwise_similarity}
\end{figure}

\paragraph{Pairwise evaluation protocol.}
For target $t$, let $y_{t,i}$ denote the experimental affinity of
ligand $i$ and let $\widehat{s}_{t,i}$ denote its predicted score.
For every within-target ligand pair $(i,j)$, using a fixed ligand
ordering, we define the experimental and predicted differences as
\begin{equation}
    \Delta y_{t,ij}
    =
    y_{t,i}-y_{t,j},
    \qquad
    \Delta \widehat{s}_{t,ij}
    =
    \widehat{s}_{t,i}-\widehat{s}_{t,j}.
\end{equation}
Each pair is assigned to one of four intervals according to its
ECFP4 Tanimoto similarity:
$<0.4$, $0.4$--$0.6$, $0.6$--$0.8$, or $>0.8$.
The resulting intervals contain 1,247, 1,802, 1,173, and 106
pairs, respectively.

For a similarity interval $b$ with pair set $\mathcal{P}_b$, the
pairwise direction accuracy is
\begin{equation}
    \operatorname{Acc}_{b}
    =
    \frac{1}{|\mathcal{P}_b|}
    \sum_{(t,i,j)\in\mathcal{P}_b}
    \mathbb{I}
    \left[
        \Delta \widehat{s}_{t,ij}
        \Delta y_{t,ij}
        >0
    \right].
    \label{eq:similarity_pairwise_accuracy}
\end{equation}
This metric measures whether the model correctly predicts which
ligand in each pair has the higher experimental affinity.

We additionally evaluate whether the magnitude of the predicted
score change tracks the magnitude of the experimental affinity
change. For each target $t$ and similarity interval $b$, we compute
\begin{equation}
    \rho_{t,b}
    =
    \operatorname{Spearman}
    \left(
        \left\{
            \Delta \widehat{s}_{t,ij}
        \right\}_{(i,j)\in\mathcal{P}_{t,b}},
        \left\{
            \Delta y_{t,ij}
        \right\}_{(i,j)\in\mathcal{P}_{t,b}}
    \right),
    \label{eq:similarity_pairwise_spearman}
\end{equation}
where $\mathcal{P}_{t,b}$ contains the ligand pairs belonging to
target $t$ and interval $b$. Figure~\ref{fig:merck_pairwise_similarity}B
reports the distribution of $\rho_{t,b}$ across targets. All eight
MERCK targets have a defined correlation in the first three
intervals, whereas seven targets have a defined correlation in the
$>0.8$ interval. Because different pairs may share the same ligand,
these statistics are used as descriptive diagnostics rather than as
independent-sample significance tests.

\paragraph{Results.}
As shown in Figure~\ref{fig:merck_pairwise_similarity}A, DrugLens
improves pairwise direction accuracy in every similarity interval.
For similarities below $0.4$, accuracy increases from $0.699$ to
$0.768$, corresponding to an absolute improvement of $6.9$
percentage points. The improvements remain similarly pronounced in
the intermediate-similarity intervals: from $0.648$ to $0.709$
for similarity $0.4$--$0.6$ and from $0.636$ to $0.700$ for
similarity $0.6$--$0.8$, giving improvements of $6.1$ and $6.4$
percentage points, respectively. Thus, the overall MERCK improvement
is not driven solely by chemically distant ligand pairs.

DrugLens also remains more accurate in the highest-similarity
interval, improving from $0.641$ to $0.651$. However, this advantage
is substantially smaller than in the other intervals. Moreover, the
$>0.8$ interval contains only 106 pairs, compared with more than one
thousand pairs in each of the other intervals, making its estimate
considerably less stable.

Figure~\ref{fig:merck_pairwise_similarity}B provides a complementary
target-level view. Across all four similarity intervals, the
distribution of pairwise difference correlations for DrugLens is
generally shifted upward relative to HypSeek. This indicates that
DrugLens improves not only the binary direction of affinity changes,
but also the consistency between predicted score differences and
experimental affinity differences across protein targets. The wider
dispersion in the $>0.8$ interval is consistent with its substantially
smaller sample size and the limited number of valid target-level
correlations.

Overall, these results show that the benefit of the target-aware
metric persists across broad chemical-similarity regimes, with the
clearest and most stable gains observed for similarities below $0.8$.
This analysis complements the MoleculeACE-Ki CliffPair experiment:
the present MERCK analysis evaluates similarity-stratified robustness
over a general lead-optimization benchmark, whereas MoleculeACE
specifically isolates highly similar ligand pairs exhibiting large
affinity changes.

\FloatBarrier
\section{Computational Latency and Cost}
\label{app:computational_latency}

This appendix evaluates the computational cost of producing complete
target-specific ligand rankings on the JACS benchmark. We report direct
wall-clock measurements for DrugLens and Boltz-2 and complement them with
a literature-based A100 throughput estimate for FEP+. Because these
methods have different native computational units and standard inputs,
we use an output-aligned campaign unit for the cross-method comparison:
the total compute required to produce ligand-level scores, and hence a
complete ranking, for all compounds in each target series.

\subsection{Benchmark and Timing Protocol}

\paragraph{Benchmark composition.}
JACS contains eight target-specific congeneric series with 199 ligands
and 330 alchemical perturbation edges in total
~\citep{wangAccurateReliablePrediction2015}. Table~\ref{tab:jacs_latency_composition}
reports the number of ligands and FEP edges for each target. DrugLens and
Boltz-2 are evaluated on the same 199 final protein--ligand pairs.


\paragraph{DrugLens pipeline.}
DrugLens is timed from the standard structure-based benchmark artifacts:
ligand SMILES from \texttt{result\_dG.csv}, a processed receptor
structure, a reference ligand, and the target FASTA sequence. For every
target, the runtime pipeline regenerates a one-conformer ligand LMDB and
a pocket LMDB using a $6\,\text{\AA}$ pocket radius. It then performs
molecule encoding, pocket encoding, target-conditioned metric-head
inference, and \texttt{metric\_neg\_score} computation. The run uses
half-precision inference and a ligand batch size of 64.

The principal DrugLens latency includes all raw-input processing,
temporary LMDB construction, encoder forward passes, and metric scoring.
Checkpoint loading and prediction-array serialization are measured
separately and excluded:
\begin{equation}
T_{\mathrm{DrugLens}}
=
\frac{
\sum_{p=1}^{8}
T^{\mathrm{raw\rightarrow score}}_{p}
}{199}.
\label{eq:druglens_latency}
\end{equation}
The resulting target-summed runtime is 15.024\,s. For completeness,
subtracting only checkpoint loading from the complete script wall clock
gives a more conservative value of 18.035\,s; all primary comparisons
below use Eq.~\eqref{eq:druglens_latency}, which is available
target-by-target and excludes prediction-file writing.

\paragraph{Boltz-2 pipeline.}
For each protein--ligand pair, we generate one YAML input and invoke
\texttt{boltz predict} with the MSA-server option. Each invocation
performs MSA generation, complex-structure prediction, and affinity
prediction~\citep{passaroBoltz2AccurateEfficient2025}. Although the official interface can
accept a directory of YAML files~\footnote{\url{https://github.com/jwohlwend/boltz/blob/main/docs/prediction.md}}, the evaluated
\texttt{per\_ligand\_rest} implementation processes ligands through
independent subprocesses. For each target,
the first invocation is treated as the warm-up/load call, and the
reported metric is
\begin{equation}
T_{\mathrm{Boltz\text{-}2}}
=
\frac{
\sum_{p=1}^{8}
\left(
T^{\mathrm{total}}_{p}
-
T^{\mathrm{first}}_{p}
\right)
}{199}.
\label{eq:boltz_latency_druglens}
\end{equation}
Because $T^{\mathrm{first}}_{p}$ also contains one complete ligand
prediction, this convention is conservative for Boltz-2.

\paragraph{Hardware and timing.}
The measured pipelines use single NVIDIA A100 80\,GB GPUs and are timed
with \texttt{time.perf\_counter()}. The primary measurements exclude the
load terms defined above while retaining the recurring data preparation
and inference required to score each ligand series. DrugLens and
Boltz-2 use their standard deployment inputs rather than identical input
modalities: DrugLens uses a prepared receptor structure and reference
ligand to define the pocket, whereas Boltz-2 predicts directly from
sequence and ligand descriptions.

\subsection{Measured JACS Latency}

Table~\ref{tab:jacs_per_target_latency_druglens} reports the per-target
latency. DrugLens scores the complete 199-pair benchmark in 15.024\,s,
or 75.50\,ms per pair. Boltz-2 requires 41,493\,s (11.53\,h), or
208.5\,s per pair. Under the measured deployment protocols, Boltz-2
therefore requires approximately $2.76\times 10^{3}$ times more
wall-clock compute than DrugLens.

\begin{table}[htbp]
\centering
\caption{Per-target computational latency on JACS, excluding checkpoint
loading. DrugLens is reported in milliseconds per pair and Boltz-2 in
seconds per pair because their runtimes differ by over three orders of
magnitude. Slowdown is Boltz-2 divided by DrugLens.}
\label{tab:jacs_per_target_latency_druglens}
\vspace{1mm}
\small
\setlength{\tabcolsep}{8pt}
\begin{tabular}{lrrrr}
\toprule
Target & $n$ & DrugLens (ms/pair) & Boltz-2 (s/pair) & Slowdown \\
\midrule
BACE1    & 36 & 78.78  & 211.5 & $2685\times$ \\
CDK2     & 16 & 102.45 & 216.1 & $2109\times$ \\
JNK1     & 21 & 69.92  & 228.8 & $3272\times$ \\
MCL1     & 42 & 59.24  & 201.4 & $3400\times$ \\
P38      & 34 & 76.85  & 219.1 & $2851\times$ \\
PTP1B    & 23 & 85.75  & 203.6 & $2374\times$ \\
Thrombin & 11 & 109.14 & 168.1 & $1540\times$ \\
TYK2     & 16 & 50.44  & 198.5 & $3936\times$ \\
\midrule
\textbf{All targets} & \textbf{199}
& \textbf{75.50} & \textbf{208.5} & $\mathbf{2762\times}$ \\
\bottomrule
\end{tabular}
\end{table}

\begin{figure}[htbp]
\centering
\includegraphics[width=0.92\textwidth]
{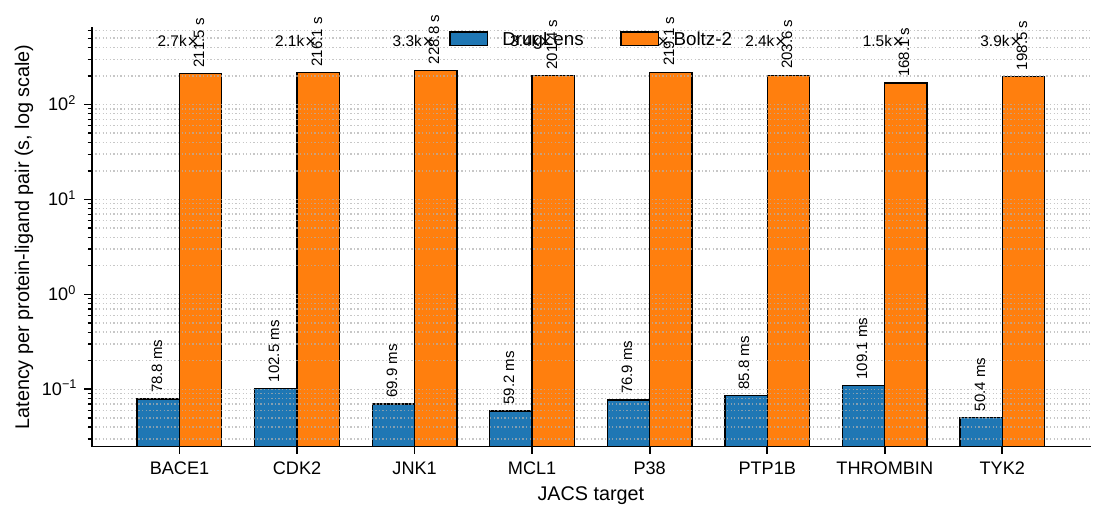}
\caption{Per-target latency of DrugLens and Boltz-2 on the 199 JACS
protein--ligand pairs. The vertical axis is logarithmic. Values above
the bars report DrugLens latency in milliseconds and Boltz-2 latency in
seconds; annotations above each target give the corresponding slowdown.}
\label{fig:jacs_per_target_latency_druglens}
\end{figure}

The DrugLens profile is dominated by raw feature-database construction:
ligand and pocket LMDB generation together require 13.60\,s, accounting
for approximately 90.5\% of its 15.02\,s raw-input-to-score runtime.
By contrast, final target-conditioned metric scoring requires only
8.57\,ms for all 199 pairs. Thus, the reported DrugLens latency already
includes its dominant data-preparation overhead rather than measuring
only the lightweight scoring head.

\subsection{Campaign-Level Comparison with FEP+}

Seconds per protein--ligand input cannot be directly compared with
seconds per alchemical perturbation edge. We therefore compare the
common scientific output: producing complete ligand rankings for all
eight JACS target series.

For FEP+, we use the NVIDIA DGX A100 drug-discovery white
paper~\citep{compas2022nvidia}. It reports aggregate throughputs of
128.8 perturbations/day for a BACE-1 one-edge workload and
35 perturbations/day for a larger six-edge workload under high-density
MIG scheduling. A DGX A100 contains eight A100 GPUs; therefore, the throughput-normalized cost is
\begin{equation}
C_{\mathrm{edge}}
=
\frac{8\times24}
{P_{\mathrm{DGX}}}
=
1.49\text{--}5.49
\ \mathrm{A100\ GPU\!\cdot h/edge},
\label{eq:fep_edge_cost_druglens}
\end{equation}
which we round to $1.5$--$5.5$ A100 GPU$\cdot$h per perturbation.

For the 330-edge JACS network,
\begin{equation}
C_{\mathrm{FEP+}}^{\mathrm{JACS}}
=
330\times(1.5\text{--}5.5)
=
495\text{--}1815
\ \mathrm{A100\ GPU\!\cdot h}.
\label{eq:fep_jacs_cost_druglens}
\end{equation}
The corresponding measured neural-model costs are
\begin{equation}
C_{\mathrm{DrugLens}}^{\mathrm{JACS}}
=
\frac{15.024}{3600}
=
0.00417
\ \mathrm{A100\ GPU\!\cdot h},
\end{equation}
and
\begin{equation}
C_{\mathrm{Boltz\text{-}2}}^{\mathrm{JACS}}
=
\frac{41493}{3600}
=
11.526
\ \mathrm{A100\ GPU\!\cdot h}.
\end{equation}

Table~\ref{tab:jacs_campaign_cost_druglens} reports the full campaign
cost, the mean cost per target obtained by dividing by eight, and the
amortized cost per ranked ligand obtained by dividing by 199. For FEP+,
the last quantity is an output-normalized share of the full perturbation
network, not the runtime of an independent protein--ligand prediction.

\begin{table}[htbp]
\centering
\caption{Campaign-level compute required to produce complete JACS ligand
rankings. DrugLens and Boltz-2 are measured on single A100 GPUs. FEP+ is
a literature-based, throughput-normalized A100 range.}
\label{tab:jacs_campaign_cost_druglens}
\vspace{1mm}
\small
\setlength{\tabcolsep}{7pt}
\begin{tabular}{lccc}
\toprule
Method
& Total JACS cost
& Average per target
& Amortized per ranked ligand \\
\midrule
\textbf{DrugLens}
& \shortstack{\textbf{0.00417 A100 GPU$\cdot$h}\\(15.02 s)}
& \shortstack{\textbf{$5.22\times10^{-4}$ A100 GPU$\cdot$h}\\(1.88 s)}
& \shortstack{\textbf{$2.10\times10^{-5}$ A100 GPU$\cdot$h}\\(75.50 ms)} \\
\textbf{Boltz-2}
& \shortstack{\textbf{11.526 A100 GPU$\cdot$h}\\(11.53 h)}
& \shortstack{\textbf{1.4407 A100 GPU$\cdot$h}\\(86.44 min)}
& \shortstack{\textbf{0.0579 A100 GPU$\cdot$h}\\(208.5 s)} \\
\textbf{FEP+}
& \textbf{495--1815 A100 GPU$\cdot$h}
& \textbf{61.88--226.88 A100 GPU$\cdot$h}
& \textbf{2.49--9.12 A100 GPU$\cdot$h} \\
\bottomrule
\end{tabular}
\end{table}

\begin{figure}[htbp]
\centering
\begin{minipage}[t]{0.325\textwidth}
\centering
\includegraphics[width=\linewidth]{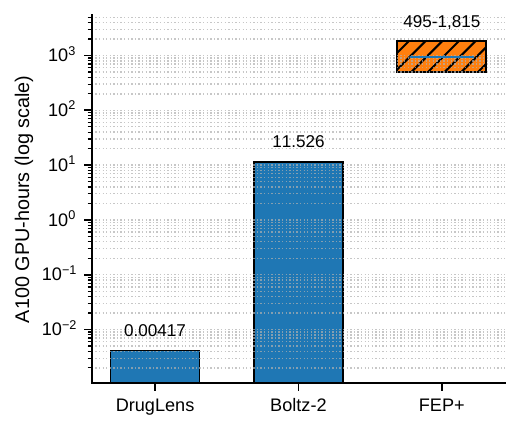}\\[-1mm]
\textbf{(a)} Total JACS cost
\end{minipage}
\hfill
\begin{minipage}[t]{0.325\textwidth}
\centering
\includegraphics[width=\linewidth]{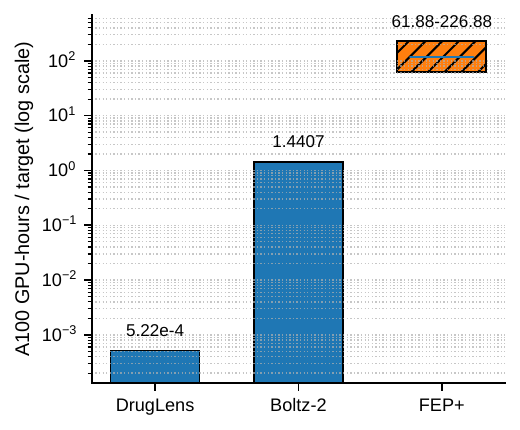}\\[-1mm]
\textbf{(b)} Average per target
\end{minipage}
\hfill
\begin{minipage}[t]{0.325\textwidth}
\centering
\includegraphics[width=\linewidth]{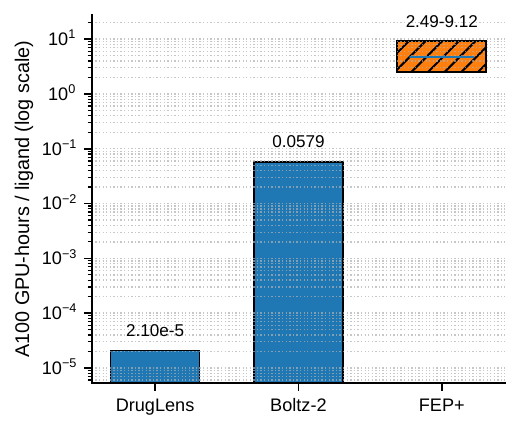}\\[-1mm]
\textbf{(c)} Amortized per ligand
\end{minipage}
\caption{Computational cost under three output-aligned normalizations.
All vertical axes use logarithmic scales. DrugLens and Boltz-2 are point
measurements. The hatched FEP+ bars show the full range induced by the
publicly reported $1.5$--$5.5$ A100 GPU$\cdot$h cost per perturbation; the
horizontal segment marks the geometric midpoint of each range.}
\label{fig:jacs_campaign_cost_druglens}
\end{figure}

Under the common campaign-level unit, Boltz-2 consumes approximately
$2762\times$ the compute of DrugLens. The FEP+ estimate is
$43.0$--$157.5\times$ the Boltz-2 cost and approximately
$1.19\times10^{5}$--$4.35\times10^{5}$ times the DrugLens cost.
On a fully utilized eight-A100 DGX system, the FEP+ estimate corresponds
to approximately 2.58--9.45 days of aggregate throughput for the
complete JACS perturbation network.

\subsection{Limitations and Interpretation}

The comparison measures deployed end-to-end cost for the same final
output---a ranked ligand series---rather than the efficiency of
architecturally identical tasks. DrugLens uses a prepared receptor
structure and reference ligand to define a local pocket and returns a
target-conditioned ranking score. Boltz-2 additionally predicts a
three-dimensional complex structure and affinity from sequence-level
inputs, while FEP+ performs explicit alchemical molecular dynamics.

The Boltz-2 result corresponds to the measured per-ligand subprocess
implementation. The official interface also supports directory inputs,
and optimized deployments could reuse cached MSAs or persistent model
workers~\citep{passaroBoltz2AccurateEfficient2025}. Conversely, the benchmark excludes
one complete first Boltz-2 prediction per target as part of the load
term, so the reported Boltz-2 average is conservative.

Finally, the FEP+ results are literature-derived throughput estimates
rather than a direct rerun of the JACS network in our environment. They
do not include manual setup, failed-edge reruns, or additional
convergence analysis and should be interpreted as aggregate A100 compute
cost rather than isolated perturbation latency.

\end{document}